\documentclass[10pt,twocolumn,letterpaper]{article}
\usepackage[pagenumbers]{cvpr}
\usepackage{graphicx}
\usepackage{amsmath,amssymb,bm}
\usepackage{booktabs}
\usepackage{xspace}
\usepackage{caption}
\usepackage{subcaption}
\usepackage{enumitem}
\usepackage{colortbl}
\usepackage{pifont}
\usepackage{tikz}
\usetikzlibrary{positioning,arrows.meta,fit,backgrounds,calc,shapes.geometric,decorations.pathreplacing}
\usepackage{microtype}

\newcommand{\TODO}[1]{\textbf{\color{red}[TODO: #1]}}
\renewcommand{\TODO}[1]{}

\newcommand{\method}{FlyRouter\xspace}

\DeclareMathOperator{\TopK}{TopK}
\DeclareMathOperator{\relu}{ReLU}
\newcommand{\R}{\mathbb{R}}
\newcommand{\G}{\mathcal{G}}

\newcommand{\best}[1]{\textbf{#1}}
\newcommand{\second}[1]{\underline{#1}}
\newcommand{\spm}{\ensuremath{\mathbin{\scriptstyle\pm}}}

\definecolor{flyblue}{HTML}{2A78D6}
\definecolor{shuforange}{HTML}{EB6834}
\definecolor{randaqua}{HTML}{1BAF7A}
\definecolor{inkgrey}{HTML}{52514E}
\definecolor{panelgrey}{HTML}{F3F2EF}
\usepackage{placeins}

\definecolor{cvprblue}{rgb}{0.21,0.49,0.74}
\usepackage[pagebackref,breaklinks,colorlinks,allcolors=cvprblue]{hyperref}
\hypersetup{pdftitle={FlyRouter: Measured Fly Motion Circuits as Routing Priors for Video Object Detection},pdfauthor={Abhineet Kumar Pandey, Ming-Ching Chang}}
\def\paperID{}
\def\confName{arXiv}
\def\confYear{2026}

\title{\method: Measured Fly Motion Circuits as Routing Priors\\for Video Object Detection}

\author{Abhineet Kumar Pandey \qquad Ming-Ching Chang\\
University at Albany, SUNY\\
{\tt\small \{apandey, mchang2\}@albany.edu}
}

\begin{document}
\maketitle

\begin{abstract}
High-resolution video detectors spend most of their computation where nothing new happens, so deciding where to compute is itself a perception problem.
The fly visual system faces an analogous pressure: it extracts behaviourally relevant motion with a small recurrent circuit whose wiring is known synapse by synapse.
We ask whether this wiring is a useful prior beyond sparsity, recurrence and training, using a connectome-constrained model of the \emph{Drosophila} motion pathway (734 free parameters) as a full-frame compound eye whose activity selects the tiles a detector processes at full resolution.
We train 47 networks with one optic-flow recipe: eight seeds of the measured graph, 12 degree-preserving rewirings, 9 random graphs and 18 finer controls.
Against the rewirings, the measured graph learns optic flow better (end-point error 5.24 \vs 5.36) and yields better frozen and fine-tuned routing features ($+5.5$, $+5.2$ AP) and full-frame routing on VisDrone-VID ($+1.5$ AUC over three router seeds, 95\% CI 0.4--2.5), and its seed mean exceeds every rewired graph on all three routing measures.
It also develops the most fly-like cells, and permuting spatial kernels keeps most of the gain whereas matching degree and reciprocity does not.
The gain does not reach detection: detector-feature routers choose tiles better, a scratch-trained student matches the distilled one, and all learned routers lie within 0.3 AP, while budgeted tile routing keeps 95\% of full-slicing AP at 45\% of detector compute.
Under the tested nulls and a shared training recipe, measured fly wiring is a representation-level prior, not a substitute for detector feedback.
\end{abstract}

\section{Introduction}
\label{sec:intro}

\begin{figure*}[t]
  \centering
  \includegraphics[width=\linewidth]{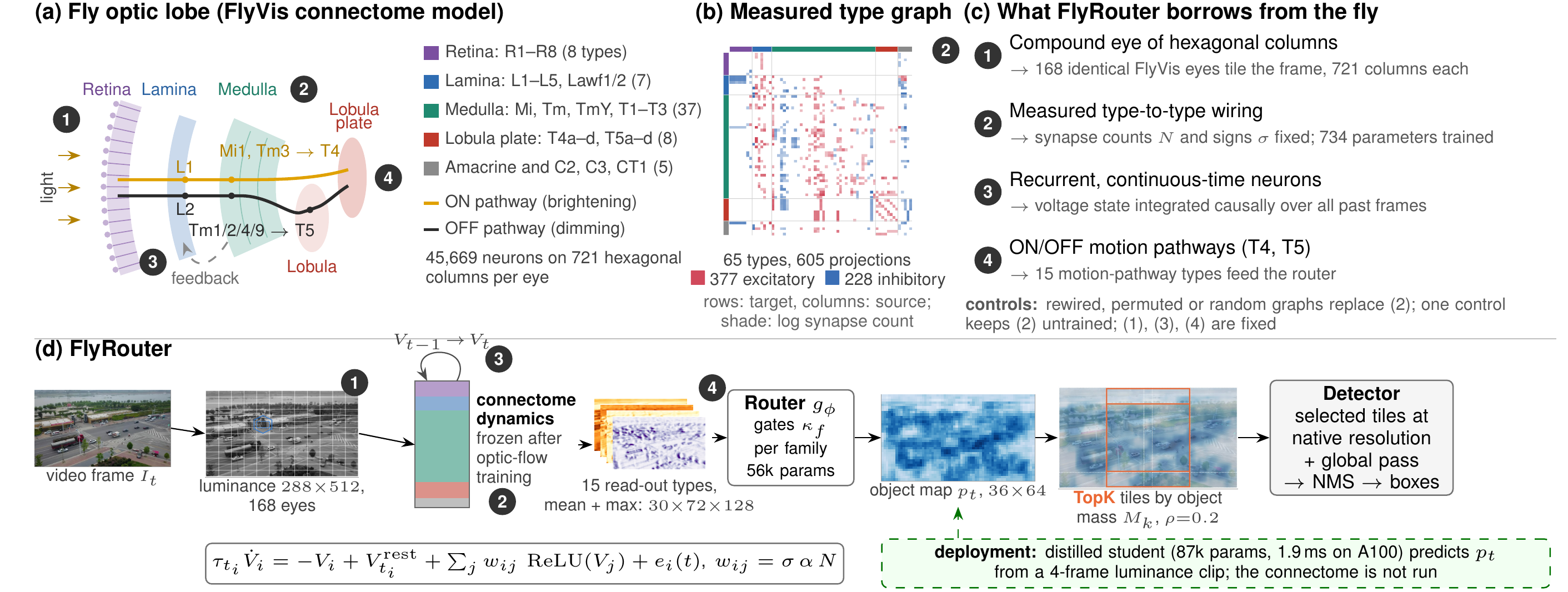}
  \caption{\textbf{From the fly optic lobe to \method.}
  \textbf{(a)}~FlyVis optic lobe~\cite{lappalainen2024connectome,shinomiya2019comparisons}: ON (L1) and OFF (L2) lamina channels pass 37 medulla types and converge on the direction-selective T4 and T5 cells.
  \textbf{(b)}~Measured type graph that fixes the wiring of every column.
  \textbf{(c)}~Borrowed ingredients; numbers mark where they enter~(d). Topology controls change only~(2); one keeps it untrained.
  \textbf{(d)}~Fifteen motion-pathway types of 168 tiled eyes drive a light router whose object map selects the full-resolution tiles for the detector, besides a global pass (thumbnails: real data). A distilled student replaces the connectome at deployment.}
  \label{fig:overview}
\end{figure*}

Video object detection on high-resolution aerial and surveillance footage is dominated by small objects.
The standard remedy---slicing each frame into full-resolution tiles and detecting in every tile~\cite{akyon2022sahi}---recovers small objects but multiplies cost by the number of tiles, although most tiles in most frames contain no new information.
Deciding where to spend computation is therefore part of the perception problem, and it has to be solved by a model that is far cheaper than the detector it controls.

The fly visual system faces an analogous pressure.
The fruit fly detects small moving targets and self-motion at high temporal resolution using an optic lobe of roughly sixty cell types per visual column~\cite{borst2010fly,takemura2017comprehensive}, and the wiring of this circuit has now been reconstructed at synaptic resolution~\cite{takemura2017comprehensive,dorkenwald2024flywire,nern2025optic}.
Lappalainen~\etal~\cite{lappalainen2024connectome} showed that a recurrent network constrained by this connectome, with only 734 free parameters, learns optic flow and predicts measured neural responses.
This motivates two questions. The \emph{scientific} one: does measured biological connectivity carry useful structure beyond sparsity, recurrence and training? The \emph{engineering} one: does exploiting that structure help a video detector decide where to compute?

The scientific question is where bio-inspired vision has been weakest: a connectome-constrained network is also sparse, recurrent, retinotopic, sign-constrained and task-trained, and any of these could explain a benefit.
We therefore design the study around matched controls: degree-preserving rewirings of the same graph~\cite{maslov2002specificity}, random graphs with the same number of projections and synapse budget, with and without one output sign per cell type (Dale's law), the same wiring with untrained parameters, parameter-matched learned convolutional routers, and routers that read the detector's own features in the style of QueryDet~\cite{yang2022querydet} and CEASC~\cite{du2023ceasc}. All connectome variants share one training recipe; the measured graph is trained with eight seeds and every null class contains several independent graphs, so we test both across networks and at the level of topologies.
This design matters: against a degree-preserving null, connectome advantages vanish early in training~\cite{dhiman2026topological}, whereas with full training and comparisons across networks rather than seeds we find a consistent, if conditional, advantage.
Our aim is not a stronger detector but a falsifiable test of whether measured wiring carries information that null wirings lack, and of where that information pays off.

\paragraph{Contributions.}
\begin{enumerate}[leftmargin=*,itemsep=1pt,topsep=2pt]
\item \textbf{A controlled measured-versus-null connectome study.} Across 47 retrained networks (8 seeds of the measured graph; 12 degree-preserving rewirings, 9 random graphs, 18 finer controls), the measured graph beats its rewirings on optic flow and on frozen, fine-tuned and full-frame routing features ($p{\le}0.007$, network level), its seed mean exceeds every rewired graph on the three routing measures, and the finer controls implicate which cell types connect (\cref{sec:topology}).
\item \textbf{Biological grounding and its limits.} The measured graph develops the most fly-like cells, and fly-likeness predicts feature quality; upstream in-circuit lesions (Mi1/Tm3, Mi4/Mi9) have larger acute effects than lesions of T4/T5; a second-connectome case study points the same way (\cref{sec:topology,sec:lesions}).
\item \textbf{Where the representation pays off, and where it does not.} \method keeps 95\% of full-slicing AP at 45\% of detector compute and runs up to $2.8{\times}$ faster, but on three datasets detector features choose tiles better, router identity moves AP by at most 0.3, and distillation adds nothing over scratch training (\cref{sec:detection,sec:generalization}). Code and networks will be released.
\end{enumerate}

\section{Related Work}
\label{sec:related}

\paragraph{Where to compute in high-resolution detection.}
Small objects in aerial imagery motivated two families of methods.
\emph{Slicing} methods run a detector on overlapping full-resolution crops~\cite{akyon2022sahi}; \emph{search} methods first predict where objects are and then refine only there, using clusters~\cite{yang2019clusdet}, density maps~\cite{li2020dmnet}, cascaded sparse queries~\cite{yang2022querydet}, or sparse convolutions with global context~\cite{du2023ceasc}.
Tiles can also be chosen from past detections~\cite{plastiras2018selective} or a relevance classifier~\cite{kittivorawong2026tetris}. Dynamic Tiling~\cite{nguyen2023dynamictiling} adapts tile overlap at inference, DenseScout~\cite{xiong2026densescout} trains a dense selector that ranks patch centres under a budget, and VGTok~\cite{islam2026vgtok} varies ViT token granularity per region.
These methods derive the allocation from single-frame appearance or the detector's own features.
\method addresses the same allocation problem with \emph{motion} computed over time by a biological circuit, executed as physical tile skipping. We re-implement the allocation heads of QueryDet and CEASC on our detector's features and compare them under identical data, targets and budgets (\cref{sec:routing}).

\paragraph{Conditional computation and video redundancy.}
Dynamic networks skip layers~\cite{wu2018blockdrop}, spatial positions~\cite{figurnov2017sact,verelst2020dynamic}, or tokens~\cite{rao2021dynamicvit,bolya2023tome}; see~\cite{han2021dynamic} for a survey.
In video, feature propagation~\cite{zhu2017dff,zhu2017fgfa}, skip-convolutions~\cite{habibian2021skip}, and eventful transformers~\cite{dutson2023eventful} exploit temporal redundancy by recomputing only what changed.
Our router plays the role of these gating functions, with features from a measured circuit.

\paragraph{Insect motion vision.}
Fly motion vision is among the best-understood neural computations: correlation-type elementary motion detection~\cite{hassenstein1956systemtheoretische} is implemented by direction-selective T4 (ON) and T5 (OFF) cells~\cite{maisak2013directional,borst2010fly}, whose inputs and wiring were mapped by electron microscopy~\cite{takemura2017comprehensive}.
Insect-inspired small-target motion detectors have long been proposed for cluttered scenes~\cite{wiederman2008model}, and event cameras offer an analogous sensing principle~\cite{gallego2022event}. These models are hand-designed; \method runs a network wired from the connectome.

\paragraph{Connectome-constrained and structure-as-prior networks.}
Task-optimised networks predict neural responses in mammalian visual cortex~\cite{yamins2014performance}.
Lappalainen~\etal~\cite{lappalainen2024connectome} constrained a recurrent network with the measured fly optic-lobe connectome and trained it on optic flow, obtaining predictions of neural activity across the visual system; related work maps model units to visual projection neurons~\cite{cowley2024mapping}, and whole-brain and whole-optic-lobe connectomes are now available~\cite{dorkenwald2024flywire,nern2025optic}.
In machine learning, randomly wired~\cite{xie2019exploring} and graph-structured~\cite{you2020graph} networks showed that topology alone shapes performance.
Whether measured wiring matters is now debated: connectome advantages vanish in early learning against a degree-preserving null~\cite{dhiman2026topological}, a rewired frozen FlyVis model loses to the measured one in document vision but not to its photoreceptor input~\cite{kuklev2026survives}, a whole-brain graph beats a rewiring in locomotion~\cite{jin2026flygm}, and circuit models fail to transfer across reconstructions~\cite{yad2026reconstruction}; see also~\cite{garciaduran2026flyillusions,li2026connectomex} (\cite{kuklev2026survives,yad2026reconstruction,li2026connectomex}: contemporaneous).
We connect these lines: we treat a measured connectome as a candidate architecture prior for a computer-vision task, and test it against degree-preserving rewirings~\cite{maslov2002specificity} and sign-respecting random graphs under identical training. Unlike these studies, we retrain every wiring from scratch, represent each wiring class by several independently trained networks, test differences statistically, and evaluate on real high-resolution video.

\section{Method}
\label{sec:method}

\subsection{Problem: routed full-resolution detection}
\label{sec:problem}
Let $I_t\in\R^{H\times W\times 3}$ be frame $t$ of a video and let $\{\mathcal{T}_k\}_{k=1}^{N}$ be a fixed set of overlapping full-resolution tiles that covers the frame (side $L{=}640$\,px, overlap $15\%$; $N{=}6$ for $1360{\times}765$ and $N{=}28$ for 4K frames).
A detector $D$ is applied to a down-scaled \emph{global view} $I_t^{\downarrow}$ and to a subset $S_t\subseteq\{1,\dots,N\}$ of tiles,
\begin{equation}
  \hat{\mathcal{B}}_t=\mathrm{NMS}\Big(D(I_t^{\downarrow})\;\cup\bigcup_{k\in S_t}\pi_k\big(D(I_t[\mathcal{T}_k])\big)\Big),
  \label{eq:routed}
\end{equation}
where $\mathrm{NMS}$ is class-wise non-maximum suppression, $\pi_k$ maps tile coordinates to the frame, and boxes that touch an interior tile border are discarded to reduce partial-object duplicates.
With $c_g$ and $c_\ell$ the cost of the global and of one tile pass ($c_g\approx c_\ell$ at equal input size), the per-frame cost relative to full slicing is
\begin{equation}
  \bar C_t=\frac{c_g+|S_t|\,c_\ell}{c_g+N c_\ell}=\frac{1+|S_t|}{1+N}.
\end{equation}
We average this detector-pass ratio over evaluated frames; it excludes router cost and is not a wall-clock speed-up.
For a spatial budget $\rho\in[0,1]$ we set $|S_t|=\lceil\rho N\rceil$.
The routing problem is to choose $S_t$ from information that is much cheaper than $D$ itself; $S_t{=}\varnothing$ is \emph{global only} and $S_t{=}\{1..N\}$ is \emph{full slicing}~\cite{akyon2022sahi}.

\subsection{Connectome-constrained teacher}
\label{sec:teacher}
\paragraph{Dynamics.}
We use the connectome-constrained network of Lappalainen~\etal~\cite{lappalainen2024connectome} (FlyVis).
It contains $65$ cell types arranged on a hexagonal lattice of $721$ visual columns ($45{,}669$ neurons).
Neuron $i$ of type $t_i$ at column $(u_i,v_i)$ has membrane potential $V_i$ evolving as
\begin{equation}
  \tau_{t_i}\,\dot V_i=-V_i+V^{\mathrm{rest}}_{t_i}+\sum_{j\in\mathrm{pre}(i)} w_{ij}\,\relu(V_j)+e_i(t),
  \label{eq:dyn}
\end{equation}
\begin{equation}
  w_{ij}=\sigma_{t_j t_i}\,\alpha_{t_j t_i}\,N_{t_j t_i}(u_i{-}u_j,\,v_i{-}v_j).
  \label{eq:weights}
\end{equation}
The synapse counts $N_{ab}(\Delta u,\Delta v)$ and the signs $\sigma_{ab}\in\{\pm1\}$ of each projection $a{\to}b$ are fixed by the connectome; the sign is the same for all outputs of a type (Dale's law) except for R8, Am, C2 and C3, whose outputs are mixed in the measured data.
The trainable parameters
$\theta=\{V^{\mathrm{rest}}_a,\tau_a\}_{a=1}^{65}\cup\{\alpha_{ab}\ge 0\}_{(a,b)\in\mathcal{E}}$, where $\mathcal{E}$ is the set of type-to-type projections (\cref{sec:controls}), are shared by all columns. Of the 605 projections in the specification, 604 connect neurons on the lattice (a single-synapse lateral Lawf1 projection does not), so $|\theta|=65+65+604=734$.
The input $e_i$ is non-zero only for photoreceptors R1--R8, which receive luminance averaged over an $s{\times}s$ box at their column centre.
We integrate \cref{eq:dyn} with forward Euler.
For video at $f$ frames/s we take $n_s=\lceil 1/(f\Delta t_{\max})\rceil$ steps per frame with $\Delta t=1/(f n_s)$ and $\Delta t_{\max}{=}20$\,ms, linearly interpolating the stimulus between frames.
The state is carried across the whole video, so the features at frame $t$ integrate all frames ${\le}t$ causally.
The network is first trained on Sintel optic flow~\cite{butler2012sintel} with a convolutional decoder, as in~\cite{lappalainen2024connectome}, and is frozen afterwards unless stated otherwise.

\paragraph{Compound-eye tiling.}
One 721-column eye spans only ${\approx}31$ columns, too coarse for small objects.
Because $\theta$ is shared across columns, the network is translation-equivariant on the lattice, so we tile the frame with identical eyes simulated as a batch and keep only each eye's interior columns, whose cores tile the image without border effects (\cref{sec:supp_eye}).
With column spacing $s{=}2$\,px on a $288{\times}512$ luminance image this gives $168$ eyes and ${\approx}37{,}000$ effective columns, one per ${\approx}5$ native pixels at $1360{\times}765$.

\paragraph{Read-out.}
For each cell type $c$ and each read-out cell $r$ of a $72{\times}128$ grid we compute both the mean and the maximum of the activity of the core neurons of type $c$ that fall in $r$:
\begin{equation}
  \bar A_{c}(r)=\frac{1}{|\Omega_{c,r}|}\sum_{i\in\Omega_{c,r}}V_i,\qquad
  \hat A_{c}(r)=\max_{i\in\Omega_{c,r}}V_i.
\end{equation}
The maximum preserves the one- or two-column responses of small targets that the mean dilutes (\cref{sec:supp_ablation}).
Cell types follow \emph{Drosophila} nomenclature~\cite{takemura2017comprehensive} (R photoreceptors, L lamina, Mi/Tm medulla neurons); T4 and T5 are the direction-selective ON (brightening) and OFF (dimming) cells, a--d for four directions.
Unless stated otherwise we read the fifteen types of the ON/OFF motion pathway (T4a--d, T5a--d, Mi1, Tm3, L1--L5), giving $\mathbf{F}_t\in\R^{30\times72\times128}$.

\subsection{Router and objective}
\label{sec:router}
The router $g_\phi$ projects each cell family $f$ (lamina, Mi, Tm, T4, T5) with a $1{\times}1$ convolution scaled by a learned gate $\kappa_f=\mathrm{sigmoid}(\eta_f)$.
A depthwise-separable block then follows, a stride-2 convolution maps to the $36{\times}64$ routing grid, and a small head outputs logits $z_t(r)$, with $p_t=\mathrm{sigmoid}(z_t)$.
Targets mark grid cells that intersect a ground-truth box dilated by $\delta{=}0.2$ of its size, in the current or the next $h{=}2$ frames, so that newly entering objects are anticipated; with $\mathcal{B}_\tau$ the ground-truth boxes of frame $\tau$,
\begin{equation}
  Y_t(r)=\max_{\tau\in[t,t+h]}\;\max_{b\in\mathcal{B}_\tau}\mathbb{1}\big[r\cap\mathrm{dil}_\delta(b)\neq\varnothing\big].
\end{equation}
We minimise a focal binary cross-entropy (BCE)~\cite{lin2017focal} with focusing parameter $\gamma{=}2$, positive weight $\beta{=}4$, small-object weight $\omega_r{=}2$ on cells covering boxes smaller than $32^2$\,px, and a mask $\mu_r$ that removes annotated ignore regions:
\begin{equation}
  \mathcal{L}_{\mathrm{route}}=\frac{\sum_r \mu_r\omega_r\big[-\beta Y(1{-}p)^{\gamma}\log p-(1{-}Y)p^{\gamma}\log(1{-}p)\big]}{\sum_r\mu_r\omega_r}.
\end{equation}
At inference each tile receives the expected object mass $M_k=\sum_{r\in\mathcal{T}_k}p_t(r)$, and $S_t=\TopK(\{M_k\},\lceil\rho N\rceil)$.

\paragraph{Routing metric.}
To evaluate routers independently of the detector we use \emph{object routing recall}.
An object is retained at budget $\rho$ if at least half of the grid cells it overlaps are among the top $\lceil\rho|\mathcal{R}|\rceil$ cells of the routing grid $\mathcal{R}$; $\mathrm{RR}@\rho$ is the fraction of retained objects.
We summarise it as the normalised area under the curve over $\rho\in[0.1,0.5]$ (AUC), and stratify by box area and by camera-compensated speed, \ie the displacement of the box centre after warping by the inter-frame homography.

\subsection{Topology controls}
\label{sec:controls}
The connectome defines a type-level graph $\G=(\mathcal{V},\mathcal{E})$ with $|\mathcal{V}|{=}65$ types and $|\mathcal{E}|{=}605$ projections.
Each projection $a{\to}b$ carries a spatial kernel $N_{ab}$ and a sign $\sigma_{ab}$.
Neuron-level shuffling would destroy retinotopy, so all controls operate on $\G$.

\emph{Degree-preserving rewiring} applies double-edge swaps $(a{\to}b,\,c{\to}d)\mapsto(a{\to}d,\,c{\to}b)$~\cite{maslov2002specificity}, $20|\mathcal{E}|$ accepted swaps in total.
Swaps that would create duplicates, new self-projections, or inputs to photoreceptors are rejected, and the $24$ within-type lateral projections are held fixed.
Each projection keeps its source, kernel and sign, so the in- and out-degree of every type, the total synapse count ($8087.25$), the output signs of every type and the amount of lateral recurrence are preserved exactly.
Rewired graphs share $30$--$37\%$ of the original projections, and reciprocity drops from $0.46$ to ${\approx}0.25$.

\emph{Random graphs} keep $|\mathcal{E}|$, draw source and target types uniformly, assign kernels from the original pool. Random graphs with and without Dale's law are secondary controls; degree-preserving rewirings are the principal matched comparison.

\emph{Finer controls} (six networks each) ask which property of $\G$ matters. \emph{Reciprocity-preserving rewiring} additionally keeps every reciprocal pair (reciprocity $0.46$): one-way projections are swapped among themselves and mutual pairs as units. \emph{Kernel-permuted} networks keep the measured projections and their synapse totals but permute spatial kernel shapes across projections; \emph{count-permuted} networks keep projections and kernel shapes but permute the per-projection synapse totals.

\emph{Untrained wiring} uses the measured graph with parameters drawn from the initial distributions.
All 47 retrained networks use the same Sintel recipe: $250$k iterations, batch $4$, Adam~\cite{kingma2015adam} with learning rate $5{\cdot}10^{-5}{\to}5{\cdot}10^{-6}$, and the activity regulariser of~\cite{lappalainen2024connectome}.
Three published checkpoints are shown but never tested.

\subsection{End-to-end trainable connectome front end}
\label{sec:trainable}
A frozen read-out tests what a circuit already encodes; it does not test whether the circuit can be \emph{adapted}.
We therefore also optimise $\theta$ for routing by back-propagating through the dynamics in \cref{eq:dyn} while keeping the wiring ($N$, $\sigma$, $\mathcal{E}$) fixed.
Training samples are single eyes placed at random positions, half of them centred near an object, over a clip of $n_f{=}6$ frames.
The state is first brought to steady state and faded in without gradients ($0.75$\,s of simulated time); gradients then flow through the $n_f n_s$ Euler steps of the clip.
A hex-aware head $h_\psi$ (two $3{\times}3$ convolutions on the axial $(u,v)$ grid) predicts per-column object labels from the activity of the fifteen read-out types at the last step.
The loss adds to $\mathcal{L}_{\mathrm{route}}$ an anchor term that keeps $\theta$ near its flow-trained values; the head is trained alone first, then $\theta$ is unfrozen and projected back onto its constraints ($\alpha\ge0$, $\tau>0$) after every step (\cref{sec:supp_trainable}). The frozen variant trains $h_\psi$ only.
Both are evaluated by per-column average precision on $480$ fixed validation patches.

\subsection{In-silico lesions}
\label{sec:lesion_method}
To identify which parts of the circuit the router relies on, we silence a set of cell types $\mathcal{X}$ during simulation by clamping $V_i\gets0$ for $t_i\in\mathcal{X}$ after every Euler step.
Because $\relu(0)=0$, the silenced neurons transmit nothing.
The router, trained on the intact network, is left unchanged and re-evaluated on the lesioned features.
We lesion the published teacher and four retrained measured-wiring teachers, each with its own router, and report only effects that hold across them.

\subsection{Distillation for deployment}
\label{sec:distill}
The teacher costs ${\approx}30$\,ms per frame on an L40 GPU.
For deployment we use knowledge distillation (KD)~\cite{hinton2015distilling} to train a student $q_\xi$ (depthwise-separable 2D encoder, depthwise 3D temporal convolution, $87$k parameters) on four cheap channels of a $T{=}4$ frame luminance clip (luminance, rectified temporal differences, local contrast). It matches the teacher's router features, routing logits, pairwise feature similarities and cell-type activity (\cref{sec:supp_impl}). After four epochs it is combined with $\mathcal{L}_{\mathrm{route}}$.

\section{Experiments}
\label{sec:experiments}

\subsection{Setup}
\label{sec:setup}
\paragraph{Data.}
\emph{VisDrone-VID}~\cite{zhu2021detection} is our main benchmark.
It has 56 training and 7 validation videos (27k frames, 10 classes, up to 4K); we report the official test-dev split (17 videos, 6{,}635 frames, 0.31M boxes).
Objects are small (24.9\% of training boxes are below $32^2$\,px) and mostly slow: the median camera-compensated displacement is $0.07\%$ of the image diagonal per frame (${\approx}1$\,px).
\emph{Anti-UAV}~\cite{jiang2021antiuav} (visible stream, $1920{\times}1080$, 20\,fps) has one small drone per frame in a mostly empty scene, the sparse regime in which routing matters most.
We use the first 300 frames of each of its 160/67/91 train/val/test videos; Sintel~\cite{butler2012sintel} is used only for optic-flow training.

\paragraph{Implementation.}
The teacher runs on $288{\times}512$ luminance with column spacing $s{=}2$\,px (168 eyes), $\Delta t{=}1/60$\,s, and $n_s{=}2$ steps per frame at 30\,fps.
Routers are trained for 12 epochs with AdamW~\cite{loshchilov2019adamw} (learning rate $2{\cdot}10^{-3}$, one-cycle schedule, batch 32) on every frame of the training videos.
We select by validation AUC and report the test split with mean${\pm}$std over seeds.
Detectors are COCO-pretrained Ultralytics YOLO11~\cite{yolo11}, fine-tuned on full frames and native-resolution $640{\times}640$ tiles: YOLO11s on VisDrone-VID, and YOLO11m on VisDrone-VID plus sliced VisDrone-DET.
Detection uses COCO-style average precision (AP; AP$_{50}$ at IoU 0.5)~\cite{lin2014coco}; AP$_S$ covers $16^2$--$32^2$\,px (tiny objects form a separate bin, \cref{sec:supp_impl}).
Detection results for all routers are replayed exactly from cached per-tile detections, since tiles are processed independently.

\subsection{Routing quality}
\label{sec:routing}

\begin{table}[t]
\centering
\caption{\textbf{Routing quality, VisDrone-VID test.}
Routing-recall AUC over budgets 10--50\% and $\mathrm{RR}@30\%$, overall and by object size and camera-compensated speed (\%).
Params: trainable router parameters (the frozen connectome adds 734). Mean$\pm$std over 3 seeds (4 for \method).
$^\dagger$Allocation heads re-implemented with our routing objective; they read the neck features of the detector's global pass and must wait for it (\cref{sec:supp_detfeat}). $^\ddagger$Image-based selector~\cite{xiong2026densescout}, re-implemented likewise.}
\label{tab:routing}
\setlength{\tabcolsep}{2.6pt}
\resizebox{\linewidth}{!}{%
\begin{tabular}{@{}lrcccccc@{}}
\toprule
Router & Params & AUC & RR@30 & tiny & small & static & fast \\
\midrule
Random & 0 & 25.5 & 21.2 & 37.0 & 29.2 & 24.5 & 12.3 \\
Frame difference & 0 & 69.8 & 74.3 & 66.0 & 76.8 & 62.2 & 83.8 \\
\quad + ego-motion comp. & 0 & 67.1 & 71.3 & 65.2 & 75.1 & 55.0 & 87.6 \\
Appearance (RGB CNN) & 7k & 73.9\spm1.1 & 78.7 & 79.8 & 79.2 & 73.1 & 79.1 \\
CNN-ConvGRU~\cite{ballas2016convgru} & 273k & 78.9\spm0.8 & 84.2 & 80.7 & 84.2 & 78.1 & 85.6 \\
CNN-3D (param.-matched) & 54k & 79.4\spm0.1 & 85.2 & 81.0 & 85.8 & 80.1 & 86.6 \\
DenseScout-style$^\ddagger$ & 1.0M & 83.6\spm2.3 & 89.6 & \best{91.5} & \second{89.9} & \second{87.4} & 87.9 \\
\midrule
QueryDet-style$^\dagger$ & 576k & 84.0\spm0.4 & 90.6 & 87.7 & 88.2 & 86.8 & 87.2 \\
QueryDet-style, small$^\dagger$ & 52k & \second{84.2\spm1.2} & \second{91.1} & 87.1 & 89.3 & 86.7 & \second{89.2} \\
CEASC-style$^\dagger$ & 13k & \best{87.2\spm0.2} & \best{93.4} & \second{91.0} & \best{92.6} & \best{90.7} & \best{91.7} \\
\midrule
Measured wiring, untrained & 56k & 75.5\spm0.5 & 80.7 & 81.9 & 82.1 & 79.4 & 77.1 \\
\textbf{\method} (teacher) & 56k & 78.5\spm0.5 & 83.7 & 84.2 & 85.3 & 78.6 & 83.7 \\
\method + CNN fusion & 327k & 79.4\spm0.9 & 84.7 & 80.1 & 83.9 & 80.2 & 86.2 \\
\textbf{\method student} (KD) & 87k & 79.7\spm0.1 & 85.4 & 84.4 & 87.0 & 78.5 & 87.2 \\
\quad student, no KD & 87k & 79.8\spm0.8 & 85.5 & 82.4 & 86.3 & 78.8 & 87.1 \\
\midrule
\textcolor{inkgrey}{Oracle (ground truth)} & -- & \textcolor{inkgrey}{90.4} & \textcolor{inkgrey}{99.0} & \textcolor{inkgrey}{99.8} & \textcolor{inkgrey}{99.6} & \textcolor{inkgrey}{99.0} & \textcolor{inkgrey}{98.8} \\
\bottomrule
\end{tabular}}
\end{table}

\begin{figure*}[t]
  \centering
  \includegraphics[width=\linewidth]{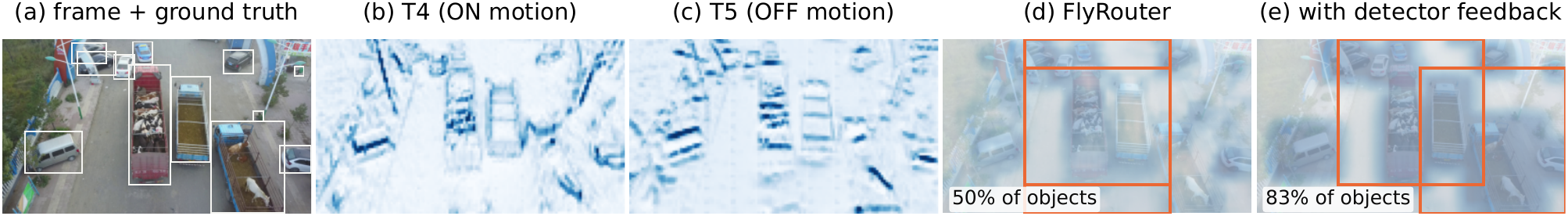}
  \caption{\textbf{What the circuit sees} (VisDrone-VID test; frame chosen by a fixed rule, \cref{sec:supp_v2v3}). T4 and T5 outline moving and stationary vehicles alike (b, c); the router picks two of six tiles (d, $\rho{=}0.2$); detector feedback moves them onto the densest traffic (e).}
  \label{fig:example}
\end{figure*}

\Cref{tab:routing} compares routers by routing quality alone, and \cref{fig:example} shows one frame.
The connectome teacher removes the main weakness of motion cues: frame differencing finds fast objects (83.8) but misses static ones (62.2), whereas the teacher handles both (78.6 static, 83.7 fast), because T4 and T5 outline stationary as well as moving vehicles (\cref{fig:example}b, c).
Training the circuit on optic flow is essential (untrained wiring: $-3.0$ AUC, $-6.6$ on fast objects).
With a 56k-parameter read-out, the teacher comes within 0.9 AUC of a learned convolutional router of matched size (79.4\spm0.1), and its distilled student matches a scratch-trained one (79.7 \vs 79.8), so KD gives no measurable benefit. Pretraining the 54k CNN-3D on the same Sintel optic flow does not help it either (77.9\spm0.6 \vs 79.4 from scratch).
Routers that read the detector's own global pass route better: a 13k-parameter CEASC-style head reaches 87.2, within 3.2 AUC of the oracle, and a QueryDet-style head of the fly router's size 84.2; an 18$\times$ larger image-based selector (DenseScout-style) reaches 83.6.

\subsection{Does the measured wiring matter?}
\label{sec:topology}

\providecommand{\nn}[1]{\,{\scriptsize\textcolor{inkgrey}{(#1)}}}
\begin{table}[t]
\centering
\caption{\textbf{Topology controls.}
Mean$\pm$std over retrained networks (count in parentheses); published checkpoints are listed separately and excluded from all tests. Router columns: router seed 42 for every network (three router seeds for the primary comparison: text).
EPE: Sintel optic-flow error of retrained networks (published checkpoints: 5.17). Patch AP: per-column routing AP, connectome frozen or fine-tuned (\cref{sec:trainable}). Router: full-frame VisDrone-VID AUC and Anti-UAV recall at 1\% of the grid.
Kernel and synapse-total permutations keep the measured projections; random graphs match projections and synapse budget, and ``Dale'' graphs give each type one output sign (the measured graph has mixed signs for Am, C2, C3, R8).
Router columns exclude the three networks (of 47) that diverge on long videos: measured 1/8, Dale 1/6, count-permuted 1/6.
$p$: one-sided Mann--Whitney; measured \vs degree-preserving is the primary comparison, other rows exploratory; two-sided tests and effect sizes: \cref{sec:supp_topology}.}
\label{tab:topology}
\setlength{\tabcolsep}{2.0pt}
\resizebox{\linewidth}{!}{%
\begin{tabular}{@{}lccccc@{}}
\toprule
& Optic flow & \multicolumn{2}{c}{Patch AP} & \multicolumn{2}{c}{Full-frame router} \\
Wiring & EPE $\downarrow$ & frozen & fine-tuned & VisDrone & Anti-UAV \\
\midrule
\textcolor{flyblue}{\textbf{Measured}} & \best{5.24\spm0.05}\nn{8} & \best{56.9\spm1.3}\nn{8} & \best{61.1\spm0.9}\nn{8} & \best{77.2\spm1.7}\nn{7} & 88.6\spm2.2\nn{7} \\
Kernels permuted & 5.28\spm0.13\nn{6} & 56.7\spm2.2\nn{6} & 59.5\spm1.9\nn{6} & 76.3\spm1.4\nn{6} & \best{89.3\spm1.2}\nn{6} \\
Synapse totals permuted & 5.38\spm0.07\nn{6} & 55.2\spm1.4\nn{6} & 59.5\spm1.3\nn{6} & 75.4\spm1.0\nn{5} & 88.3\spm0.9\nn{5} \\
Degree + reciprocity & 5.35\spm0.05\nn{6} & 51.4\spm2.1\nn{6} & 56.4\spm1.1\nn{6} & 74.4\spm1.3\nn{6} & 88.4\spm1.0\nn{6} \\
\textcolor{shuforange}{Degree-preserving} & 5.36\spm0.10\nn{12} & 51.4\spm1.7\nn{12} & 55.9\spm2.0\nn{12} & 74.6\spm1.7\nn{12} & 87.4\spm1.1\nn{8} \\
\textcolor{randaqua}{Random, Dale} & 5.38\spm0.03\nn{6} & 47.2\spm4.0\nn{6} & 53.1\spm2.4\nn{6} & 73.6\spm1.8\nn{5} & 87.4\spm2.3\nn{4} \\
Random, no Dale & 5.38\spm0.10\nn{3} & 47.6\spm5.1\nn{3} & 52.4\spm3.0\nn{3} & 70.9\spm2.2\nn{3} & 84.7\spm3.3\nn{3} \\
Untrained, measured & -- & 39.3\nn{1} & 39.2\nn{1} & 75.5\nn{1} & 81.9\spm0.6\nn{3} \\
\textcolor{inkgrey}{Published (not tested)} & \textcolor{inkgrey}{5.17\spm0.04\nn{3}} & \textcolor{inkgrey}{58.9\spm0.6\nn{3}} & \textcolor{inkgrey}{61.6\spm0.6\nn{3}} & -- & -- \\
\midrule
$p$, \vs kernels permuted & 0.53 & 0.5 & 0.07 & 0.12 & 0.78 \\
$p$, \vs degree-preserving & 0.002 & $10^{-5}$ & $10^{-5}$ & 0.001 & 0.02 \\
$p$, \vs random, Dale & $3{\cdot}10^{-4}$ & $3{\cdot}10^{-4}$ & $3{\cdot}10^{-4}$ & 0.005 & 0.32 \\
\bottomrule
\end{tabular}}
\end{table}

\begin{figure*}[t]
  \centering
  \includegraphics[width=\linewidth]{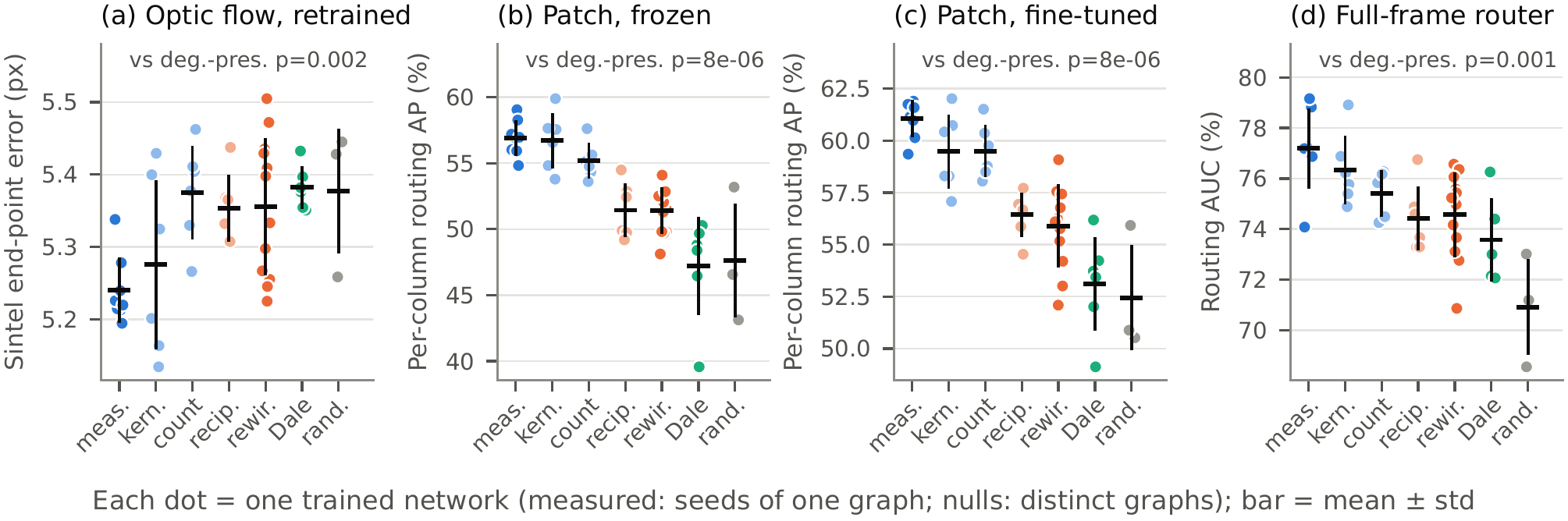}
  \caption{\textbf{Measured wiring beats matched null wirings on all four measures.} Each dot is one trained network (measured: training seeds of one graph; nulls: distinct graphs); bars: mean$\pm$std. (a) Sintel end-point error after identical training. (b) Routing AP of the frozen circuit with a fixed minimal read-out. (c) The same after fine-tuning the circuit's 734 parameters end-to-end. (d) Full-frame router AUC, VisDrone-VID test, one router per network. kern. / count: permuted kernel shapes / synapse totals; recip.: degree + reciprocity; rewir.: degree-preserving; Dale / rand.: random graphs with / without Dale's law. Counts in \cref{tab:topology}.}
  \label{fig:topology}
\end{figure*}

\Cref{tab:topology,fig:topology} compare the 47 retrained networks (published checkpoints are shown but not tested); under the shared recipe the measured wiring is the best prior on all four measures.
First, it learns its own task better: its optic-flow end-point error (EPE) is lower than that of rewirings ($p{=}0.002$) and of random graphs ($p{=}3{\cdot}10^{-4}$).
Second, its activity is a better routing representation: with a minimal read-out (a two-layer convolution per column) it gains $+5.5$ AP over rewirings and $+9.7$ AP over sign-respecting random graphs, with almost no overlap between the distributions (\cref{fig:topology}b).
Third, the advantage survives optimisation: when the circuit parameters themselves are fine-tuned for routing, every wiring improves and the measured wiring stays best (61.1 \vs 55.9). Connectivity and training are both required; the untrained measured wiring is worst (39.3).
Fourth, it reaches the full-frame router: over three router seeds, 76.9 \vs 75.4 AUC for 7 measured and 12 rewired teachers ($+1.5$, 95\% CI 0.4--2.5, $g{=}1.2$, $p{=}0.007$; seed 42 alone: $+2.6$), robust to Holm correction~\cite{holm1979simple}, EPE adjustment, a mixed model and counting the diverged measured network as failed ($p{=}0.016$; \cref{sec:supp_topology}).
Measured networks are seeds of one graph, rewired ones distinct graphs; at the topology level the measured seed mean beats all 12 rewired graphs on both patch APs and routing (graph-level $p{=}1/13$, the minimum attainable), so the claim is conditional on one connectome, the sampled nulls and the FlyVis recipe. On Anti-UAV its lead at tight budgets ($+1.2$ points, $p{=}0.02$, 95\% CI $-0.7$ to 2.6) is exploratory.
The measured wiring is also the most biologically faithful: after training, the ON/OFF polarity of its cell types correlates with recordings~\cite{lappalainen2024connectome} at 0.77, against 0.18 for rewirings ($p{=}2{\cdot}10^{-5}$), and across networks this agreement predicts patch AP ($\rho{=}0.74$; \cref{sec:supp_topology}).

Graph statistics do not carry the benefit: preserving degrees \emph{and} reciprocity exactly does not help (EPE 5.35, frozen AP 51.4, 74.4 AUC), whereas keeping the measured projections with permuted spatial kernels matches the measured wiring on optic flow, frozen patch AP and routing ($p{=}0.53$, $0.5$, $0.12$) and trails only after fine-tuning (59.5 \vs 61.1, $p{=}0.07$); permuting synapse totals costs more (EPE 5.38, 75.4 AUC). Which cell types connect, and how strongly, matters more than kernel shapes.
A second-connectome case study points the same way: an optic lobe rebuilt from the male central nervous system (CNS) connectome~\cite{malecns2026} and trained with the same recipe routes better than a degree-preserving rewiring of it (77.3 \vs 75.7 AUC; a single rewired network, so not yet separated from network-to-network variation; \cref{sec:supp_v2v3}).

\subsection{Which circuits does routing use?}
\label{sec:lesions}

\begin{figure*}[t]
  \centering
  \includegraphics[width=\linewidth]{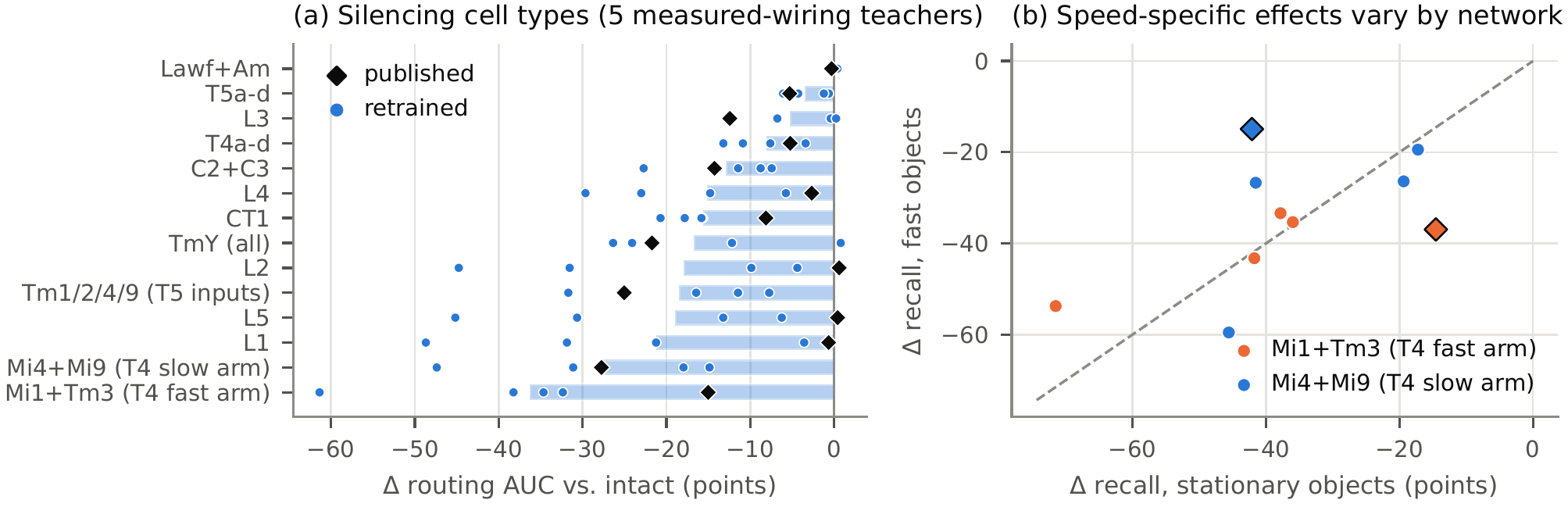}
  \caption{\textbf{In-silico lesions} of the frozen teacher with the router unchanged (VisDrone-VID test): published teacher (\ding{117}) and four retrained measured-wiring teachers (dots); bars: means. (a) In every network, acutely silencing the inputs of the motion detectors hurts routing more than silencing the detectors. (b) Change in routing recall at a 30\% budget, stationary \vs fast objects; off-diagonal points are speed-specific, and the published teacher's opposite-direction effects do not recur in retrained ones.}
  \label{fig:lesions}
\end{figure*}

\Cref{fig:lesions} silences groups of cell types in the teacher and re-evaluates the unchanged router.
One finding holds in all five teachers: lesions of the direction-selective outputs T4 and T5 cost little ($-3$ to $-13$ and $-1$ to $-6$ AUC), whereas lesions of their \emph{inputs} cost far more (Mi1+Tm3 $-15$ to $-61$, Mi4+Mi9 $-15$ to $-47$), and the wide-field Lawf/Am types are dispensable ($|\Delta|{\le}0.4$).
Upstream in-circuit lesions thus have larger acute effects than lesions of the motion detectors themselves; because silencing propagates through the recurrent circuit, this is a total effect, not a measure of which read-out channels the router uses directly.
Finer dependencies, \eg on lamina types or object speed (\cref{fig:lesions}), differ between networks, so lesion maps should come from several networks (\cref{sec:supp_v2v3}).

\subsection{Detection accuracy, compute and latency}
\label{sec:detection}

\begin{table}[t]
\centering
\caption{\textbf{Routed detection, VisDrone-VID test} (YOLO11m, VID+DET).
Compute relative to full slicing (global pass + all tiles). Learned routers: mean$\pm$std over three router seeds, detector fixed; other rows: single evaluations. Paired video bootstrap at $\rho{=}0.2$ (17 videos, $B{=}1000$): \method$-$CNN $+0.09$ AP [$-0.10$, $+0.32$], $-$rewired $+0.11$ [$-0.20$, $+0.39$], $-$random $+0.47$ [$+0.24$, $+0.98$]; full slicing$-$\method $+1.37$ [$+0.60$, $+2.20$].
$^\dagger$Detector-feature routers (\cref{tab:routing}).}
\label{tab:detection}
\setlength{\tabcolsep}{3.5pt}
\resizebox{\linewidth}{!}{%
\begin{tabular}{@{}lcccc@{}}
\toprule
Method & Compute & AP & AP$_{50}$ & AP$_{S}$ \\
\midrule
Global pass only & 0.17 & 24.64 & 49.35 & 9.11 \\
Full slicing~\cite{akyon2022sahi} & 1.00 & 27.50 & 54.72 & 11.97 \\
\midrule
\multicolumn{5}{@{}l}{\emph{Routed, budget $\rho{=}0.2$}}\\
\quad Random tiles & 0.45 & 25.66 & 51.41 & 11.63 \\
\quad Detector-confidence mass & 0.45 & 26.32 & 52.48 & 11.60 \\
\quad Detector-confidence uncertainty & 0.45 & 26.16 & 52.33 & 11.33 \\
\quad Frame difference & 0.45 & 25.67 & 51.42 & 11.62 \\
\quad CNN-3D router & 0.45 & 25.98\spm0.05 & 51.87\spm0.20 & 11.63\spm0.04 \\
\quad QueryDet-style$^\dagger$ & 0.45 & 26.15\spm0.06 & 52.06\spm0.12 & 11.81\spm0.05 \\
\quad CEASC-style$^\dagger$ & 0.45 & 26.16\spm0.01 & 52.17\spm0.03 & 11.55\spm0.04 \\
\quad \method, rewired teacher & 0.45 & 26.02 & 52.05 & 12.08 \\
\quad \textbf{\method} & 0.45 & 26.07\spm0.05 & 51.97\spm0.10 & 11.88\spm0.04 \\
\quad \textbf{\method student} & 0.45 & 26.02\spm0.03 & 51.89\spm0.06 & 11.85\spm0.05 \\
\quad \textcolor{inkgrey}{Oracle} & \textcolor{inkgrey}{0.45} & \textcolor{inkgrey}{26.37} & \textcolor{inkgrey}{52.40} & \textcolor{inkgrey}{12.12} \\
\multicolumn{5}{@{}l}{\emph{Routed, budget $\rho{=}0.5$}}\\
\quad Random tiles / CNN-3D & 0.59 & 26.20 / 26.64 & 52.42 / 53.14 & 11.58 / 11.86 \\
\quad CEASC-style / QueryDet-style & 0.59 & 26.66 / 26.69 & 53.01 / 53.09 & 11.83 / 11.86 \\
\quad \method / Oracle & 0.59 & 26.70 / \textcolor{inkgrey}{26.96} & 53.13 / \textcolor{inkgrey}{53.59} & 11.91 / \textcolor{inkgrey}{12.10} \\
\bottomrule
\end{tabular}}
\end{table}

\Cref{tab:detection} reports routed detection with the stronger detector (accuracy--compute curves: \cref{sec:supp_more}).
Routing makes tiling cheap: 20\% of the tiles retain 95\% of full-slicing AP (26.07 \vs 27.50) at 45\% of the compute and recovers half of the gap between the global pass (24.64) and full slicing.
Which router chooses the tiles matters little on this dataset: even the oracle exceeds random tiles by only 0.71 AP, all learned routers lie within 0.18 AP (25.98--26.16), and the untrained detector-confidence baseline (26.32) is best. With objects in nearly every tile, we claim no AP advantage from biological wiring. A detection-aware oracle reaches 27.10 AP (\cref{sec:supp_headroom}), which locates the remaining headroom in the occupancy target that all routers share.
\begin{table}[t]
\centering
\caption{\textbf{Recovery of objects the global pass misses} (VisDrone-VID test): 32.7k objects without a same-class global detection at IoU 0.5 that a full-resolution tile recovers. Share whose recovering tile is selected (\%); tiny: ${<}16^2$\,px, at $\rho{=}0.2$. \method rows: one router per network.}
\label{tab:missed}
\setlength{\tabcolsep}{4pt}
\resizebox{\linewidth}{!}{%
\begin{tabular}{@{}lcccc@{}}
\toprule
Router & $n$ & $\rho{=}0.2$ & tiny & $\rho{=}0.5$ \\
\midrule
Random tiles & 10 & 55.0 & 72.3 & 72.1 \\
Detector confidence (untrained) & 1 & \best{73.8} & \best{84.6} & \best{84.7} \\
CNN-3D & 3 & 63.1 & 66.9 & 80.1 \\
\method, measured wiring & 7 & 64.0 & 68.8 & 80.6 \\
\method, degree-preserving & 12 & 63.3 & 67.2 & 79.8 \\
CEASC-style$^\dagger$ & 3 & 68.2 & 76.1 & 81.0 \\
Detector feedback, male CNS & 3 & 68.9 & 75.7 & 81.9 \\
\textcolor{inkgrey}{Tile-choice oracle} & -- & \textcolor{inkgrey}{91.4} & \textcolor{inkgrey}{94.1} & \textcolor{inkgrey}{97.2} \\
\bottomrule
\end{tabular}}
\end{table}

\paragraph{Objects the global pass misses.}
On a router-independent subset where routing should matter, objects the global pass misses (37\%) but a full-resolution tile recovers (10.6\%), a tile-choice oracle reaches 91\% at $\rho{=}0.2$, learned routers 63--69\%, and the untrained detector-confidence baseline 74\% (\cref{tab:missed}); random tiles recover more tiny missed objects than any motion router.
Measured wiring recovers $+0.7$ points more than degree-preserving rewirings at $\rho{=}0.2$ (95\% CI $-0.6$ to $1.9$) and $+0.7$ at $\rho{=}0.5$ (0.1 to 1.4), and no more than sign-respecting random graphs.
Where AP is decided, the wiring advantage is thus below one point; the bottleneck is the occupancy objective all routers share.

\paragraph{Latency.} A 1.9\,ms student replaces the ${\approx}30$\,ms connectome teacher. On an A100, routing at $\rho{=}0.2$ cuts latency from 22.8 to 17.4\,ms in PyTorch, from 24.3 to 11.1\,ms with TensorRT ($2.2{\times}$) and from 52.7 to 18.9\,ms at 4K ($2.8{\times}$); detector-feature routers give the same speed-up (older GPUs: \cref{sec:supp_latency}).

\subsection{Sparse small targets: Anti-UAV}
\label{sec:antiuav}

\begin{table}[t]
\centering
\caption{\textbf{Anti-UAV (visible), test.} Routing recall at tight budgets (\% of drones kept with 1\% / 2\% of grid cells) and detection with the router choosing two of eight tiles ($\rho{=}0.16$, plus the global pass; 33\% of full-slicing compute). Mean$\pm$std over 3 router seeds. Control wirings: \cref{tab:topology}.}
\label{tab:antiuav}
\setlength{\tabcolsep}{3pt}
\resizebox{\linewidth}{!}{%
\begin{tabular}{@{}lcccc@{}}
\toprule
& \multicolumn{2}{c}{Routing recall} & \multicolumn{2}{c}{Detection, 2 tiles}\\
Router & RR@1\% & RR@2\% & AP & AP$_S$ \\
\midrule
Global pass only (11\% compute) & -- & -- & 52.15 & 17.64 \\
Full slicing (100\% compute) & -- & -- & 52.87 & 18.05 \\
\midrule
Random tiles & 0.0 & 0.0 & 52.34 & 17.16 \\
Frame difference & 63.3 & 75.7 & 53.00 & 19.39 \\
Detector-confidence mass & -- & -- & 52.83 & 19.25 \\
Appearance (RGB CNN) & 84.2 & 88.6 & 52.87 & 19.02 \\
CNN-3D (param.-matched) & 91.1\spm0.3 & 93.8\spm0.4 & 52.81\spm0.01 & 20.90\spm0.27 \\
QueryDet-style$^\dagger$ & \best{93.4\spm0.7} & 95.6\spm0.6 & 52.83\spm0.00 & 20.80\spm0.07 \\
CEASC-style$^\dagger$ & \best{93.4\spm0.3} & \best{95.8\spm0.2} & 52.83\spm0.00 & 20.76\spm0.15 \\
DenseScout-style$^\ddagger$ & 91.9\spm1.7 & 93.8\spm1.6 & 52.82\spm0.02 & 20.97\spm0.20 \\
\midrule
\textbf{\method} (published teacher) & 91.3\spm0.4 & 94.3\spm0.3 & 52.87\spm0.02 & 20.71\spm0.19 \\
\bottomrule
\end{tabular}}
\end{table}

Anti-UAV, with one drone per $1920{\times}1080$ frame, is the sparse regime in which routing should matter most (\cref{tab:antiuav}), and here it pays off fully: two of eight tiles (33\% of the compute) match full slicing in AP (52.87). At tight budgets measured teachers keep more drones than rewired ones (88.6 \vs 87.4\% at 1\%, $p{=}0.02$) but not more than sign-respecting random graphs, and detector-feature routers again route best (93.4\%). Every learned router lies within 0.06 AP, because the global pass alone reaches 52.2 AP on these moderately large drones.

\subsection{Second detector, tile size, infrared, and domain transfer}
\label{sec:generalization}
The picture is the same with \emph{RT-DETR-l}~\cite{zhao2024rtdetr}, other tile sizes, \emph{infrared} Anti-UAV, and transfer to \emph{UAVDT}~\cite{du2018unmanned} (\cref{sec:supp_general}).\label{sec:ablation}
Ablations (max pooling: $+4.7$ AUC) and negative results are in \cref{sec:supp_ablation,sec:supp_neg}.
Beyond the motion pathway, we add a lobula, central brain and mushroom body (FlyWire~\cite{dorkenwald2024flywire}, male CNS~\cite{malecns2026}) and detector feedback (\cref{sec:supp_v2v3}): feedback dominates (79.7 $\to$ 89.6 AUC), fly stages add ${\le}0.9$ on top, and routed AP stays within 0.3.

\section{Discussion and Conclusion}
\label{sec:conclusion}

Measured fly wiring is a useful prior for representation, not for detection.
Under matched nulls and one training recipe, the measured graph learns optic flow better and develops the most fly-like cells, and its routing features beat every rewired graph; the finer controls tie this gain to which cell types connect and how strongly, not to degree, reciprocity or kernel shape.
The gain stops at the detector.
Budgeted routing saves 55\% of detector compute at 95\% of full-slicing AP, yet learned routers differ by at most 0.3 AP, detector features choose tiles better, and an untrained detector-confidence baseline recovers the most missed objects.
The occupancy objective that all routers share, not the representation, limits detection; coupling biological priors to detection-aware objectives and detector feedback is the natural next step.
Methodologically, a connectome prior is only testable against matched nulls, with many networks per wiring and a topology-level test: with three networks per wiring, the routing gain reaches significance in only 57\% of draws (\cref{sec:supp_robust}).

\smallskip
\noindent
{\bf Limitations.}
One measured connectome, trained with eight seeds, is compared with null graphs trained once each under a recipe designed for it; null-graph seed replicates, a matched hyper-parameter sweep and more male-CNS rewirings remain open. Three of 47 networks diverge on long videos, comparison routers are re-implementations, secondary analyses are exploratory, and aerial detection is dual-use.

\section*{LLM Usage Statement}
We used a large language model (Claude, ChatGPT) to help polish and rewrite the text, debug code, and validate the manuscript. The authors reviewed all LLM-assisted content and take full responsibility for it.
All results come from experiments run on real data; the LLM did not generate data or results.
The authors designed the study, verified every number, figure and claim against the underlying outputs, and take full responsibility for the content.

{
    \small
    \bibliographystyle{ieeenat_fullname}
    \bibliography{main}
}

\clearpage
\onecolumn
\appendix
\renewcommand{\topfraction}{0.9}\renewcommand{\bottomfraction}{0.8}\renewcommand{\textfraction}{0.07}\renewcommand{\floatpagefraction}{0.75}\setcounter{topnumber}{3}\setcounter{bottomnumber}{2}\setcounter{totalnumber}{5}
\renewcommand{\thesection}{\Alph{section}}
{\noindent\Large\bfseries Appendix\par}\vspace{6pt}
\noindent The appendix follows the order of the main text.
\Cref{sec:supp_impl} gives implementation details, the compound eye and the comparison routers;
\cref{sec:supp_topology} the measured-\vs-null study (controls, effect sizes, robustness, fine-tuning, biological validation);
\cref{sec:supp_ablation} routing ablations;
\cref{sec:supp_detection} detection, its headroom and latency;
\cref{sec:supp_general} generalization to other detectors, tile sizes and datasets;
\cref{sec:supp_v2v3} the stages beyond the motion pathway, detector feedback and the lesion map;
\cref{sec:supp_neg} negative results.
\Cref{tab:supp_evidence} maps each claim of the paper to its evidence.

\begin{table}[!htbp]
\centering
\caption{\textbf{Where each claim is supported.} Measured \vs degree-preserving wiring unless stated; differences are measured minus control with 95\% bootstrap CIs; the unit is an independently trained network.}
\label{tab:supp_evidence}
\small\setlength{\tabcolsep}{4pt}
\begin{tabular}{@{}p{0.3\linewidth}p{0.545\linewidth}l@{}}
\toprule
Claim & Evidence & Where \\
\midrule
\multicolumn{3}{@{}l}{\emph{1. Measured wiring is a better prior than matched null wirings}}\\
Better on all four measures & EPE $-0.12$ [$-0.17$, $-0.05$]; frozen patch AP $+5.5$ [4.2, 6.8]; fine-tuned $+5.2$ [4.0, 6.4]; routing $+1.5$ AUC [0.4, 2.5] over three router seeds & \cref{tab:supp_effect}, \cref{sec:supp_robust} \\
Not a statistical artefact & exact permutation tests, all $p{\le}0.002$ after Holm; mixed model for router seeds $+1.5$ [0.3, 2.7]; counting the diverged network as failed, $p{=}0.016$ & \cref{sec:supp_robust} \\
Holds at the level of topologies & measured seed mean above all 12 rewired graphs on both patch APs and routing ($p{=}1/13$, the minimum attainable) & \cref{sec:supp_robust} \\
Needs many networks per wiring & three-network comparisons reach significance on routing in only 57\% of draws & \cref{sec:supp_robust} \\
Not explained by optic-flow quality & wiring effect at equal EPE: $+5.3$ / $+6.4$ AP, $+2.6$ AUC & \cref{sec:supp_robust} \\
Not explained by a weak read-out & the gap grows with read-out capacity, from $+3.9$ (46 parameters) to $+7.8$ AP (313k) & \cref{tab:capacity} \\
Which connections matter, not graph statistics & rewirings that also preserve reciprocity still trail by 5.5 AP (frozen); permuted kernel shapes: CIs include zero except after fine-tuning & \cref{tab:supp_effect} \\
\midrule
\multicolumn{3}{@{}l}{\emph{2. Biological grounding}}\\
Most fly-like cells & polarity 0.77 \vs 0.18, T4/T5 tuning 0.41 \vs 0.20, motion tuning 0.52 \vs 0.22 & \cref{sec:supp_bio} \\
Fly-likeness predicts feature quality & Spearman $\rho{=}0.74$ with patch AP over all 47 networks ($p{=}4{\cdot}10^{-9}$) & \cref{sec:supp_bio} \\
Advantage sits upstream of T4/T5 & lesion map over five teachers; Mi1/Tm3 linear probe 0.694 \vs 0.657 ($p{=}0.001$) & \cref{fig:brain_map}, \cref{sec:supp_bio} \\
Second connectome points the same way & male-CNS optic lobe 77.3 \vs 75.7 AUC against its rewiring (case study) & \cref{sec:supp_v2v3} \\
\midrule
\multicolumn{3}{@{}l}{\emph{3. Where the representation pays off, and where it does not}}\\
95\% of full-slicing AP at 45\% compute & full accuracy--compute curves on VisDrone-VID and Anti-UAV & \cref{fig:pareto,fig:antiuav_pareto} \\
Up to 2.8$\times$ faster & measured on A100, RTX 2080 Ti and GTX 1080 Ti (2.8--3.8$\times$ at 4K) & \cref{sec:supp_latency} \\
Detector features choose tiles better & on every test set; adding fly motion never lifts them above the CEASC-style head alone (87.2 AUC) & \cref{fig:routing_all}, \cref{tab:supp_fusion} \\
Router identity barely moves AP & the same with RT-DETR-l, four tile sizes, infrared and UAVDT & \cref{sec:supp_general} \\
The bottleneck is the shared objective & a detection-aware reference gains 0.95 AP over the best router; learned routers are within 0.35 AP of their occupancy target & \cref{sec:supp_headroom} \\
KD adds nothing & scratch 79.8 \vs KD 79.7 AUC & \cref{tab:ablation} \\
\bottomrule
\end{tabular}
\end{table}

\section{Implementation details}
\label{sec:supp_impl}
\Cref{tab:supp_hparams} lists all hyper-parameters. Every run stores its configuration, seed, git state, environment and per-epoch log; code, configurations and the scripts that regenerate every number and figure will be released.
Detection AP follows COCO (IoU 0.50--0.95)~\cite{lin2014coco} with native-pixel area bins tiny $<16^2$, small $16^2$--$32^2$ (AP$_S$), medium $32^2$--$96^2$ and large $\ge96^2$; ignored boxes count as crowd, and detections inside ignore regions are removed. Latency (\cref{sec:supp_latency}) is measured with real sparse execution, CUDA-synchronised.

\paragraph{Data.}
VisDrone-VID: train 56 videos / 24{,}201 frames / 1{,}105{,}516 boxes; val 7 / 2{,}846 / 114{,}132; test-dev 17 / 6{,}635 / 307{,}799.
Anti-UAV (visible, first 300 frames per video): train 160 / 47{,}591 frames, val 67 / 19{,}712, test 91 / 27{,}003.
The camera-compensated speed of VisDrone objects (fraction of the image diagonal per frame) has quartiles $3.1{\cdot}10^{-4}$, $6.9{\cdot}10^{-4}$ and $1.6{\cdot}10^{-3}$: most objects are near-static relative to the scene.

\begin{table}[!htbp]
\centering
\caption{\textbf{Hyper-parameters.}}
\label{tab:supp_hparams}
\setlength{\tabcolsep}{3pt}
\begin{tabular}{@{}ll@{}}
\toprule
\multicolumn{2}{@{}l}{\emph{Teacher (FlyVis~\cite{lappalainen2024connectome})}}\\
Cell types / columns per eye / neurons & 65 / 721 / 45{,}669 \\
Free / fixed parameters & 734 / 2{,}959 \\
Optic-flow training & Sintel, 250k it., batch 4, Adam $5{\cdot}10^{-5}{\to}5{\cdot}10^{-6}$ \\
Euler step / steps per frame & $\Delta t{=}1/(f n_s)$, $n_s{=}\lceil 1/(0.02f)\rceil$ ($n_s{=}2$ at 30\,fps) \\
Warm-up & 1\,s grey steady state + 0.5\,s contrast fade-in \\
Compound eye & $E{=}15$, margin $m{=}4$, spacing $s{=}2$\,px, 168 eyes on $288{\times}512$ \\
Read-out & 15 types (T4a--d, T5a--d, Mi1, Tm3, L1--L5), mean+max, $72{\times}128$ \\
\midrule
\multicolumn{2}{@{}l}{\emph{Router}}\\
Grid / target dilation / future horizon & $36{\times}64$ / $\delta{=}0.2$ / $h{=}2$ frames \\
Loss & focal BCE, $\gamma{=}2$, $\beta{=}4$, small-object weight 2 \\
Optimiser & AdamW, lr $2{\cdot}10^{-3}$, wd $10^{-4}$, one-cycle, 12 epochs, batch 32 \\
\midrule
\multicolumn{2}{@{}l}{\emph{End-to-end connectome fine-tuning}}\\
Clip / batch / iterations & 6 frames (12 Euler steps) / 12 eyes / 5{,}000 \\
Warm-up (no gradient) & 0.5\,s grey + 0.25\,s fade-in (0.75\,s, \cref{sec:trainable}) \\
Head warm-up / lr head / lr $\theta$ & 1{,}000 it. / $10^{-3}$ / $3{\cdot}10^{-5}$ (Adam) \\
Anchor weight $\lambda$ & 0.1 \\
\midrule
\multicolumn{2}{@{}l}{\emph{Detector and tiles}}\\
Detectors & YOLO11s (VID), YOLO11m (VID + sliced VisDrone-DET), COCO init. \\
Tiles & $640{\times}640$ native, overlap 15\%, global pass at 640 \\
Merge & class-wise NMS (IoU 0.6), cut-box removal at interior tile borders \\
\midrule
\multicolumn{2}{@{}l}{\emph{Student}}\\
Input / params / latency & $T{=}4$, ($Y$, $D^{+}$, $D^{-}$, contrast) / 87k / 1.9\,ms (A100, FP16) \\
KD weights & feature 1, route 1, relational 0.1, activity 0.5; task loss from epoch 4 \\
\bottomrule
\end{tabular}
\end{table}

\subsection{Compound eye}
\label{sec:supp_eye}
Column $(u,v)$ of an eye centred at $\mathbf{c}$ samples the luminance image at $(y,x)=\mathbf{c}+s\,(u+\tfrac{v}{2},\;v)$, the layout used for training.
A column has hexagonal distance $d(u,v)=\max(|u|,|v|,|u{+}v|)$ from the eye centre; we keep only columns with $d\le R=E-m$ (eye radius $E{=}15$, margin $m{=}4$).
The largest axis-aligned rectangle inside this hexagon maximises $4AB$ subject to $B=R-A/2$, giving $A{=}R$ and $B{=}R/2$, so eyes are placed on a grid with pitch $(2Bs,\,2As)$; a unit test checks that every router cell is covered by at least one eye core.

We verified alignment with a $6{\times}6$\,px bright square moving at 4\,px/frame over a static random texture.
After 30 frames the maximal deviation of every T4 subtype from its median lies in the router cell containing the square, T5 (OFF) peaks one cell behind at the trailing dark edge, and T4b, the subtype tuned to the stimulus direction, responds most strongly (0.46 \vs 0.20 for T4a).
The tiling therefore preserves retinotopy and direction selectivity.

\subsection{Distillation loss}
The student $q_\xi$ reads $Y$, the rectified temporal differences $\relu(\pm(Y_t-Y_{t-1}))$ and the local contrast $Y-G*Y$ with a Gaussian kernel $G$. The loss
\begin{equation}
\begin{aligned}
  \mathcal{L}_{\mathrm{KD}}={}&\|F_S-F_T\|^2+\mathrm{BCE}\big(z_S,\mathrm{sigmoid}(z_T)\big)\\
  &+\lambda_r\mathcal{L}_{\mathrm{rel}}+\lambda_a\|A_S-\tilde A_T\|^2
\end{aligned}
\end{equation}
(subscripts $S$, $T$: student, teacher) matches the teacher's router features $F_T$, its routing logits $z_T$, the pairwise feature similarities ($\mathcal{L}_{\mathrm{rel}}$) and the standardised cell-type activity $\tilde A_T$, which the student predicts as $A_S$.

\subsection{Comparison routers}
\label{sec:supp_detfeat}
\paragraph{Detector confidence.}
The two detector-confidence routers in \cref{tab:detection,tab:missed,tab:antiuav} have no trainable parameters and reuse the detections of the global pass, which is run anyway. Every global-pass detection with score $s$ is rasterised onto the $36{\times}64$ routing grid with weight $s$ (\emph{mass}, the expected number of objects in a cell) or $4s(1{-}s)$ (\emph{uncertainty}, largest where the cheap pass is unsure); weights are summed per cell and tiles are chosen by the shared Top-$K$ rule. A frame without detections receives tiny random values, so its tiles are chosen at random.

\paragraph{QueryDet- and CEASC-style heads.}
Both read the neck features (P3/P4/P5, strides 8/16/32) of the frozen YOLO11m global pass on the current frame, cropped from the letterboxed input with RoI-Align onto the router grid (P3), half (P4) and quarter (P5) resolution.
\emph{QueryDet-style}~\cite{yang2022querydet}: level-specific $1{\times}1$ projections, a query head shared across levels (3 conv layers, width 128; small variant: 2 layers, width 32) on P4 and P5, and a soft cascade at inference, $p = \sigma(q_4)\,\sigma(\uparrow q_5)$.
\emph{CEASC-style}~\cite{du2023ceasc}: one $3{\times}3$ mask convolution per level plus a global-context term from the level's mean feature; a position is active if any level activates it, and the adaptive multi-layer masking-ratio loss ties the mean mask activation of each level to the foreground fraction.
Each level is supervised with the shared focal routing loss. Unlike the original methods, the heads are trained with the routing objective on a frozen detector rather than end-to-end with the detection loss, and they select tiles rather than sparse-convolution positions.

\paragraph{DenseScout-style selector.}
Following~\cite{xiong2026densescout}: an ImageNet-pretrained MobileNetV3-Small backbone (strides 8/16/32), a Tiny-FPN ($1{\times}1$ laterals to 64 channels, nearest-neighbour top-down fusion) and a small heatmap head that outputs one $80{\times}80$ map from the 640-px letterboxed frame (1.006M parameters; 1.01M in the original), trained with colour jitter. It reads the image rather than the detector, so it can run in parallel with the global pass. Differences from the original: the map is cropped to the image content and resampled to the shared router grid, it is trained with the shared focal routing loss instead of a CenterNet-style Gaussian focal loss, and tiles are chosen by the shared Top-$K$ rule. It reaches VisDrone-VID test AUC 83.6\spm2.3 (seeds 80.9 / 86.4 / 83.4) and Anti-UAV RR@1\% 91.9\spm1.7 with 52.82 AP at two tiles (\cref{tab:routing,tab:antiuav}); its routed VisDrone-VID AP at $\rho{=}0.2$ (25.98) is not listed in \cref{tab:detection}.

\section{Measured versus null wiring}
\label{sec:supp_topology}

\subsection{Control graphs}
All degree-preserving rewirings preserve exactly (verified on the compiled connectomes) the in- and out-degree of all 65 types, the synapse budget per central column (8087.25), the 24 lateral within-type projections, and each type's output-sign pattern, including the four mixed-sign types of the measured graph (Am, C2, C3, R8). Compiled on the full 721-column eye, their total synapse counts differ from the measured graph by 1--4\%, most likely because projections of different spatial spread are truncated differently at the eye border.
They share 30--37\% of the measured projections, reduce reciprocity from 0.46 to 0.22--0.26 and feed-forward-loop motifs from 2{,}058 to ${\approx}$1{,}600.
Random graphs have no degree constraint (in-degree $L_1$ distance 240), reciprocity ${\approx}0.15$ and ${\approx}$900 feed-forward loops.
The first three random graphs drew a per-edge sign for the two types without outgoing projections in the measured graph (Mi11, Tm30), which violates Dale's law for these two types (``no Dale''); six further random graphs give every type a single output sign (``Dale'', stricter than the measured graph). Random graphs have slightly different numbers of type-pair parameters (735 free, ${\approx}$2{,}980 fixed). All 47 networks were trained with the same recipe.

\paragraph{Unstable networks.}
Three of the 47 retrained networks (measured seed 3, Dale-random seed 0, count-permuted seed 2) develop runaway activity on long videos: their responses exceed the float16 range in 72 of 80 (measured seed 3) and 73 of 80 (count-permuted seed 2) VisDrone videos, and float32 re-simulation gives values up to $2{\cdot}10^{31}$, $4{\cdot}10^{37}$ and $8{\cdot}10^{37}$, so the dynamics diverge rather than merely saturate.
All three are stable on Sintel clips and on the 6-frame patches of the patch experiments, where they are included; they are excluded from full-frame routing, where their routers have non-finite losses from the first epoch (no router was trained on count-permuted seed 2). This removes one network each from the measured (1/8), Dale-random (1/6) and count-permuted (1/6) groups; no degree-preserving, reciprocity-preserving, kernel-permuted or no-Dale network diverges. The exclusion does not favour the measured wiring (\cref{sec:supp_robust}, check (v)).

\subsection{Effect sizes}
\label{sec:supp_effect}
\Cref{tab:supp_effect} gives, for each measure and control, the difference from the measured wiring with a 95\% bootstrap CI and Hedges' $g$; the unit is the trained network, and only retrained networks enter. For the primary comparison (degree-preserving) the intervals exclude zero for optic flow, both patch measures and VisDrone-VID routing; the Anti-UAV difference does not, and we treat it as exploratory. Kernel-permuted networks are indistinguishable from the measured ones except after fine-tuning, where the bootstrap interval just excludes zero but the rank test does not ($p{=}0.07$). Router rows use router seed 42; with three router seeds the primary routing difference is $+1.5$ AUC [0.4, 2.5], $g{=}1.2$.

\begin{table}[!htbp]
\centering
\caption{\textbf{Effect sizes, measured wiring minus each control} (unit: independently trained network; retrained networks only). Difference of means with 95\% bootstrap CI (networks resampled within groups, 10{,}000 draws) and Hedges' $g$. The first column is the primary comparison; the others are exploratory. CIs that include zero are in grey.}
\label{tab:supp_effect}
\small\setlength{\tabcolsep}{1.6pt}\providecommand{\cellg}[2]{\begin{tabular}[t]{@{}c@{}}#1\\ #2\end{tabular}}
\begin{tabular}{@{}lccccc@{}}
\toprule
Measure & Degree-pres. & Recip. & Kernels perm. & Counts perm. & Random, Dale \\
\midrule
Optic-flow EPE $\downarrow$ & \cellg{$-$0.12 [$-$0.17, $-$0.05]}{$g$=$-$1.4} & \cellg{$-$0.11 [$-$0.16, $-$0.07]}{$g$=$-$2.2} & \textcolor{inkgrey}{\cellg{$-$0.04 [$-$0.13, +0.06]}{$g$=$-$0.4}} & \cellg{$-$0.13 [$-$0.19, $-$0.07]}{$g$=$-$2.2} & \cellg{$-$0.14 [$-$0.18, $-$0.10]}{$g$=$-$3.3} \\[2pt]
Patch AP, frozen & \cellg{+5.5 [+4.2, +6.8]}{$g$=3.3} & \cellg{+5.5 [+3.7, +7.2]}{$g$=3.0} & \textcolor{inkgrey}{\cellg{+0.2 [$-$1.6, +2.0]}{$g$=0.1}} & \cellg{+1.7 [+0.4, +3.0]}{$g$=1.2} & \cellg{+9.7 [+7.2, +13.1]}{$g$=3.3} \\[2pt]
Patch AP, fine-tuned & \cellg{+5.2 [+4.0, +6.4]}{$g$=3.0} & \cellg{+4.6 [+3.7, +5.6]}{$g$=4.4} & \cellg{+1.6 [+0.1, +3.1]}{$g$=1.1} & \cellg{+1.6 [+0.4, +2.6]}{$g$=1.4} & \cellg{+7.9 [+6.2, +9.9]}{$g$=4.4} \\[2pt]
VisDrone AUC & \cellg{+2.6 [+1.2, +4.1]}{$g$=1.5} & \cellg{+2.8 [+1.2, +4.2]}{$g$=1.7} & \textcolor{inkgrey}{\cellg{+0.8 [$-$0.8, +2.3]}{$g$=0.5}} & \cellg{+1.8 [+0.4, +3.1]}{$g$=1.2} & \cellg{+3.6 [+1.8, +5.3]}{$g$=2.0} \\[2pt]
Anti-UAV RR@1\% & \textcolor{inkgrey}{\cellg{+1.2 [$-$0.7, +2.6]}{$g$=0.7}} & \textcolor{inkgrey}{\cellg{+0.1 [$-$1.7, +1.6]}{$g$=0.1}} & \textcolor{inkgrey}{\cellg{$-$0.8 [$-$2.7, +0.8]}{$g$=$-$0.4}} & \textcolor{inkgrey}{\cellg{+0.2 [$-$1.6, +1.6]}{$g$=0.1}} & \textcolor{inkgrey}{\cellg{+1.2 [$-$1.4, +3.5]}{$g$=0.5}} \\[2pt]
\bottomrule
\end{tabular}
\end{table}

\subsection{Robustness of the comparison}
\label{sec:supp_robust}
We checked five ways in which the primary comparison could mislead, always on the common stable subset (7 measured \vs 12 degree-preserving networks for every measure; published checkpoints never enter). \Cref{tab:topology} uses all 8 measured networks for the EPE and patch columns, so its $p$-values differ slightly; every conclusion is the same.

\emph{(i) Distributional assumptions.} An exact permutation test recomputes the difference of group means for all 50{,}388 assignments of the 19 networks to groups of 7 and 12. One-sided $p$ is $6{\cdot}10^{-4}$ for optic-flow EPE, $2{\cdot}10^{-5}$ for frozen and for fine-tuned patch AP, and $0.002$ for VisDrone-VID routing AUC (router seed 42; $0.007$ for the mean over three router seeds). Holm's correction for four tests leaves all four at or below $0.002$. Two-sided Mann--Whitney tests give $p{=}0.001$, $4{\cdot}10^{-5}$, $4{\cdot}10^{-5}$ and $0.003$. We call the comparison primary rather than pre-registered, since no dated analysis plan exists.

\emph{(ii) Confounding by optic-flow quality.} An analysis of covariance (ANCOVA), regressing the outcome on a wiring indicator and Sintel EPE, estimates the wiring effect at equal EPE: $+5.3$ AP [3.1, 7.6] frozen, $+6.4$ AP [4.3, 8.4] fine-tuned and $+2.6$ AUC [0.4, 4.9] for routing, close to the unadjusted differences. EPE does not predict frozen AP or routing AUC ($p{=}0.88$, $0.99$), and for fine-tuned AP the association runs against the confound ($p{=}0.05$). With all control families in one regression, the adjusted routing advantage is $+2.6$ AUC ($p{=}0.004$).

\emph{(iii) Repeated router seeds.} A linear mixed model $y_{ns}{=}\beta_0{+}\beta_1 m_n{+}u_n{+}\varepsilon_{ns}$ (run $s$ of network $n$, measured-wiring indicator $m_n$, network effect $u_n{\sim}\mathcal{N}(0,\sigma_u^2)$, seed noise $\varepsilon_{ns}{\sim}\mathcal{N}(0,\sigma_\varepsilon^2)$), fitted by REML to 57 runs on 19 networks (router seeds 42--44), gives $\hat\beta_1{=}{+}1.5$ AUC [0.3, 2.7] (one-sided $p{=}0.008$). Router seeds vary about as much as networks ($\hat\sigma_u{=}1.0$, $\hat\sigma_\varepsilon{=}1.1$ AUC; intra-class correlation 0.46), so we average router seeds within a network before network-level tests; the single-seed difference ($+2.6$) overstates the effect.

\emph{(iv) Seed \vs topology replication.} The measured class repeats one graph with training seeds 0--7, whereas each degree-preserving network is a distinct graph trained with seed 0. At the topology level, the measured seed mean exceeds all 12 rewired graphs on frozen and fine-tuned patch AP and routing AUC ($z{=}3.1$, 2.5, 1.2 null-graph s.d., routing seed-averaged; graph-level randomisation $p{=}1/13$, the minimum attainable with 12 null graphs), and one rewired graph matches it on EPE ($p{=}2/13$). The spread across training seeds of the measured graph equals that across rewired graphs (1.2 AUC each, seed-averaged). The claim is therefore conditional on one measured connectome and the sampled nulls; seed replicates of individual null graphs remain open.
The number of networks matters as much as the test: drawing three measured and three rewired networks in all 7{,}700 possible ways, an exact test reaches its smallest attainable $p$ ($1/20$) in every draw for both patch APs but in only 57\% of draws for seed-averaged routing AUC, so a three-network comparison would miss the routing gain almost half of the time.

\emph{(v) Instability.} Counting the diverged measured network as the worst router (8 \vs 12) keeps $p{=}0.016$ (two-sided 0.03).

\subsection{Read-out capacity}
\begin{figure}[!htbp]
  \centering
  \includegraphics[width=0.55\linewidth]{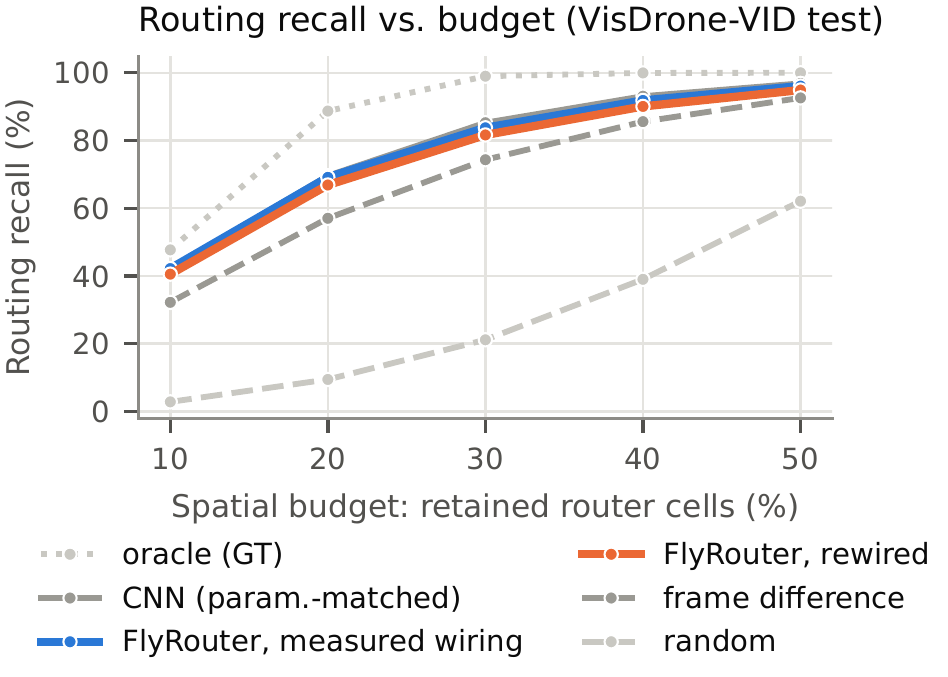}
  \caption{\textbf{Routing recall vs.\ spatial budget} (VisDrone-VID test). Measured wiring (blue) and its degree-preserving rewiring (orange) both lie far above frame differencing at every budget; the gap between them is small in this full-frame setting (+1.5 AUC), so \cref{sec:topology} establishes it over 19 networks and three router seeds rather than from single curves.}
  \label{fig:budget}
\end{figure}

The wiring gap could be an artefact of the small read-out. \Cref{tab:capacity} rules this out: with heads from 46 to 313k parameters the gap does not shrink but grows, from 3.9 to 7.8 AP. In the pooled full-frame setting the measured and rewired teachers are close at every budget (\cref{fig:budget}), which is why the routing difference is established over 19 networks and three router seeds.

\begin{table}[!htbp]
\centering
\caption{\textbf{Read-out capacity does not erase the wiring gap.} Frozen connectomes, per-column patch AP (\%) with heads of increasing size; 5 measured \vs 5 rewired networks (6 rewired for the default head). The default is the two-layer head of \cref{tab:topology}, which averages all 8 measured and 12 rewired networks (56.9 \vs 51.4).}
\label{tab:capacity}
\setlength{\tabcolsep}{4pt}
\begin{tabular}{@{}lcccc@{}}
\toprule
Head (params) & Measured & Rewired & Gap & $p$ \\
\midrule
linear (46) & 39.5\spm1.8 & 35.6\spm1.0 & $+3.9$ & 0.004 \\
1 layer (1.1k) & 50.8\spm0.9 & 46.6\spm1.6 & $+4.1$ & 0.004 \\
2 layers (13.7k) & 58.1\spm1.3 & 51.6\spm0.9 & $+6.5$ & 0.002 \\
3 layers (313k) & 64.8\spm0.8 & 57.0\spm3.3 & $+7.8$ & 0.004 \\
\bottomrule
\end{tabular}
\end{table}

\subsection{End-to-end fine-tuning}
\label{sec:supp_trainable}
The fine-tuning loss is
\begin{equation}
  \mathcal{L}=\mathcal{L}_{\mathrm{route}}\big(h_\psi(\mathbf{V}_{\theta}),Y\big)+\lambda\,\frac{1}{|\theta|}\sum_{j}\Big(\frac{\theta_j-\theta^{0}_j}{|\theta^{0}_j|+\epsilon}\Big)^2,
  \label{eq:anchor}
\end{equation}
where the anchor term keeps the parameters near their flow-trained values $\theta^0$ ($\lambda{=}0.1$, $\epsilon$ small).
The head is trained alone for the first 1k iterations; $\theta$ is then unfrozen with learning rate $3{\cdot}10^{-5}$ and, after every step, projected back onto its constraints ($\alpha{\ge}0$, $\tau{>}0$) with the parameter clamping of the FlyVis code, so the connectome's signs never change. Gradients flow through all Euler steps of the clip; the warm-up state is detached.

\paragraph{Why the warm-up and the anchor.}
Without head warm-up and with learning rate $10^{-4}$ for $\theta$, 5 of 13 runs collapsed: validation AUROC stayed at the chance level of the untrained head (0.557) while the relative parameter drift exceeded 2, because the read-out cells had been driven silent early on.
With the head warm-up, the lower learning rate and the anchor of \cref{eq:anchor}, none of the 50 trained networks (47 retrained, 3 published) collapsed, and fine-tuning improved every one of them, by 1.5--9.6 AP (mean 4.5 over the 47 retrained networks); the untrained wiring stays at its frozen level (39.2 \vs 39.3 AP). All fine-tuned results in \cref{tab:topology} use this protocol for every wiring.

\subsection{Biological validation}
\label{sec:supp_bio}
We scored every trained network against fly recordings with the three tests of FlyVis~\cite{lappalainen2024connectome}, each a Pearson correlation in $[-1, 1]$.
\emph{Polarity:} the flash response index $\mathrm{FRI}{=}(r_\mathrm{ON}{-}r_\mathrm{OFF})/(r_\mathrm{ON}{+}r_\mathrm{OFF})$ of each cell type, with $r$ the peak response of the central cell to an ON or OFF flash (radius 6 columns, responses shifted to be non-negative), correlated with the known polarity ($\pm1$) over the 32 types where it is known.
\emph{Motion tuning:} the direction selectivity index $\mathrm{DSI}{=}|\sum_\theta r(\theta)e^{i\theta}|/\sum_\theta |r(\theta)|$ from peak responses to edges moving in 12 directions, averaged over edge widths and speeds, correlated with a binary direction-selectivity label over the 18 types with recordings.
\emph{T4/T5 tuning:} the 12-direction tuning curve of each T4 and T5 subtype correlated with the recorded curve, averaged over the eight subtypes.

Over the stable retrained networks (7 measured \vs 12 degree-preserving), the measured wiring scores higher on all three: polarity 0.77 \vs 0.18 ($p{=}2{\cdot}10^{-5}$, exact permutation), T4/T5 tuning 0.41 \vs 0.20 ($p{=}0.001$) and motion tuning 0.52 \vs 0.22 ($p{=}0.016$). Polarity and T4/T5 tuning also exceed every other control, including permuted kernels and permuted synapse totals ($p{\le}0.011$); motion tuning does not exceed these two ($p{=}0.28$, $0.58$), which keep the measured projections between cell types.
Fly-likeness predicts function: across all 47 networks, polarity has a Spearman correlation of $\rho{=}0.74$ with frozen and with fine-tuned patch AP ($p{=}4{\cdot}10^{-9}$ for both) and $\rho{=}0.43$ with VisDrone-VID routing AUC ($p{=}0.003$, 44 networks).

\paragraph{Linear probes} locate the advantage in the same cells as the lesions (\cref{sec:lesions}). A logistic regression predicts object presence in each $4{\times}4$ block of the activity grid from the mean and maximum activity of the 15 read-out types, or of one family alone (test ROC-AUC). With Mi1 and Tm3 alone, the inputs of T4, the measured wiring is clearly better (0.694 \vs 0.657, $p{=}0.001$); with all 15 types pooled over $4{\times}4$ blocks, this coarse probe does not separate the wirings (0.714 \vs 0.721, $p{=}0.92$). At single-column resolution, which small objects require, the gap is clear even for a 46-parameter linear head ($+3.9$ AP, \cref{tab:capacity}).

\section{Routing ablations}
\label{sec:supp_ablation}
\begin{figure}[!htbp]
  \centering
  \includegraphics[width=0.55\linewidth]{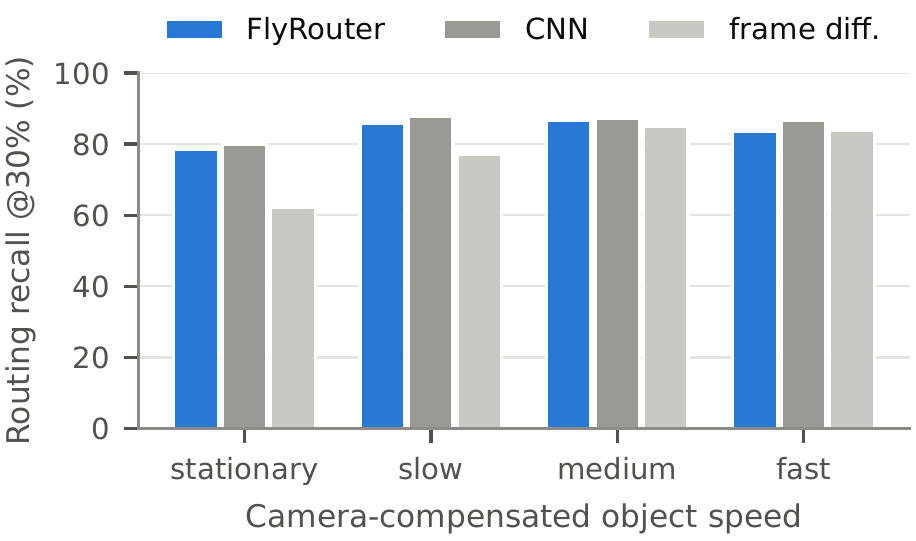}
  \caption{\textbf{Routing recall by camera-compensated object speed} (VisDrone-VID test). Frame differencing collapses on static objects; the connectome teacher does not.}
  \label{fig:supp_speed}
\end{figure}

\begin{figure}[!htbp]
  \centering
  \includegraphics[width=\linewidth]{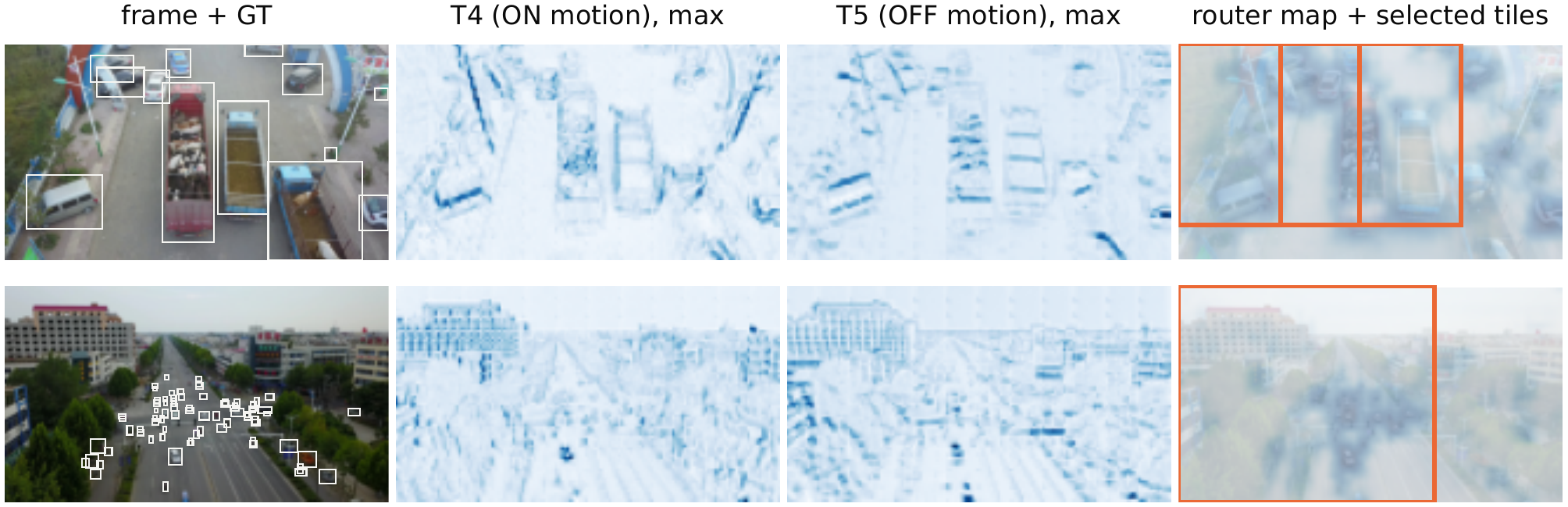}
  \caption{\textbf{Teacher activity} (VisDrone-VID test). From left: frame with ground truth, max-pooled T4 and T5 activity of the compound eye, router probabilities and the tiles selected at $\rho{=}0.2$. Direction-selective responses outline object edges, including those of slowly moving vehicles. These two frames were picked by hand to show the T4/T5 maps clearly; frames chosen by a router-independent rule are in \cref{fig:qualitative_v3,fig:qualitative_all}.}
  \label{fig:supp_qual}
\end{figure}

\Cref{tab:ablation} lists the design ablations. The per-cell maximum (\cref{sec:teacher}) is the largest single gain, $+4.7$ AUC over the mean read-out, and the fifteen motion-pathway types are as good as all 57 non-receptor types. With 10\% of the training videos the fly router leads the parameter-matched CNN-3D (71.5 \vs 68.8 AUC); with more data the two converge. Distillation matches scratch training but does not beat it. \Cref{fig:supp_speed} breaks routing recall down by object speed, and \cref{fig:supp_qual} shows the teacher's T4 and T5 activity on two frames.

\paragraph{Routing-target settings.}
With single seeds, VisDrone-VID test AUC is 81.3, 79.5 and 76.0 for target dilation $\delta{=}0$, 0.1 and 0.4 (default 0.2: 78.5), and 77.7 and 78.4 for future horizons $h{=}0$ and 4 (default 2). As these are single runs on the test split, we did not use them to change the defaults; a replicated comparison on the validation split is left open.

\paragraph{Adding fly motion to detector-feature routers.}
\Cref{tab:supp_fusion} asks whether motion features help a router that already sees the detector's features. For the CEASC-style head they do not: every motion branch, from the connectome or a CNN, lowers its AUC (84.0--86.3 \vs 87.2). The larger QueryDet-style head gains 1.0 AUC from the measured teacher and 0.3 from the CNN-3D. Detector features are the stronger routing signal, and fly motion adds little to them.

\begin{table}[!htbp]
\centering
\caption{\textbf{Ablations} (routing AUC, VisDrone-VID test). Rows without $\pm$ are single runs. Rows marked ``mean read-out'' use the mean-only read-out of the first row and are comparable only with each other (with the final read-out the untrained wiring reaches 75.5, \cref{tab:routing}).}
\label{tab:ablation}
\setlength{\tabcolsep}{3pt}
\begin{tabular}{@{}llc@{}}
\toprule
& Variant & AUC \\
\midrule
\emph{Read-out} & mean, $36{\times}64$, all 57 non-receptor types & 72.7\spm0.2 \\
& + per-cell max & 77.4\spm0.6 \\
& + finer $72{\times}128$ grid & 78.3\spm1.2 \\
& + motion-pathway types only (15) & \textbf{78.5\spm0.5} \\
& + FlyVis optic-flow decoder output (mean read-out) & 73.5 \\
\midrule
\emph{Cell families} & T4 only / T5 only / T4+T5 & 72.1 / 70.3 / 70.9 \\
\emph{(mean read-out)} & Mi+Tm / photoreceptors+lamina & 70.6 / 70.1 \\
& all $-$T4 / all $-$T5 & 71.6 / 72.9 \\
& T4, T5, Mi1, Tm3, L1--L5 & \textbf{74.1} \\
\midrule
\emph{Training data} & fraction of training videos & 5\% / 10\% / 25\% / 50\% / 100\% \\
& \method (mean read-out) & 59.8 / 62.6 / 68.3 / 71.7 / 72.7 \\
& CNN-ConvGRU & 66.8 / 67.9 / 72.3 / 75.4 / 78.9 \\
& \method (final read-out, 3 seeds) & 67.9 / 71.5 / 73.9 / 76.7 / 78.5 \\
& CNN-3D (3 seeds) & 68.3 / 68.8 / 74.2 / 77.5 / 79.4 \\
\midrule
\emph{Eye geometry} & spacing 1.5 / 2 / 3\,px (3 seeds) & 79.0 / 78.5 / 75.7 \\
& eye border 2 / 4 / 8 columns (3 seeds) & 79.2 / 78.5 / 78.5 \\
\midrule
\emph{Teacher} & untrained wiring / pretrained ensemble members (mean read-out) & 69.0 / 72.4, 73.1 \\
\midrule
\emph{Distillation} & scratch / full KD / activity-KD only & 79.8\spm0.8 / 79.7\spm0.1 / 78.7 \\
\bottomrule
\end{tabular}
\end{table}

\begin{table}[!htbp]
\centering
\caption{\textbf{Adding fly motion to detector-feature routers} (VisDrone-VID test AUC, 3 seeds). The motion branch enters at feature level through a zero-initialised residual.}
\label{tab:supp_fusion}
\setlength{\tabcolsep}{4pt}
\begin{tabular}{@{}lcc@{}}
\toprule
Router & Params & AUC \\
\midrule
CEASC-style alone & 13k & \textbf{87.2\spm0.2} \\
\quad + measured teacher & 162k & 85.6\spm0.3 \\
\quad + retrained measured teacher & 162k & 84.7\spm0.6 \\
\quad + rewired teacher & 162k & 84.0\spm0.6 \\
\quad + CNN-3D (parameter-matched) & 160k & 85.9\spm0.9 \\
\quad + streaming and camera-compensated teacher & 168k & 86.3\spm0.7 \\
QueryDet-style alone & 576k & 84.0\spm0.4 \\
\quad + measured teacher / + CNN-3D & 725k & 85.0\spm0.7 / 84.3\spm0.7 \\
\midrule
\method, camera-compensated teacher only & 56k & 78.3\spm0.9 \\
\method, streaming + compensated & 61k & 79.8\spm0.4 \\
\bottomrule
\end{tabular}
\end{table}

\section{Detection, headroom and latency}
\label{sec:supp_detection}

\subsection{Accuracy--compute curves}
\label{sec:supp_more}
\begin{figure}[!htbp]
  \centering
  \includegraphics[width=0.55\linewidth]{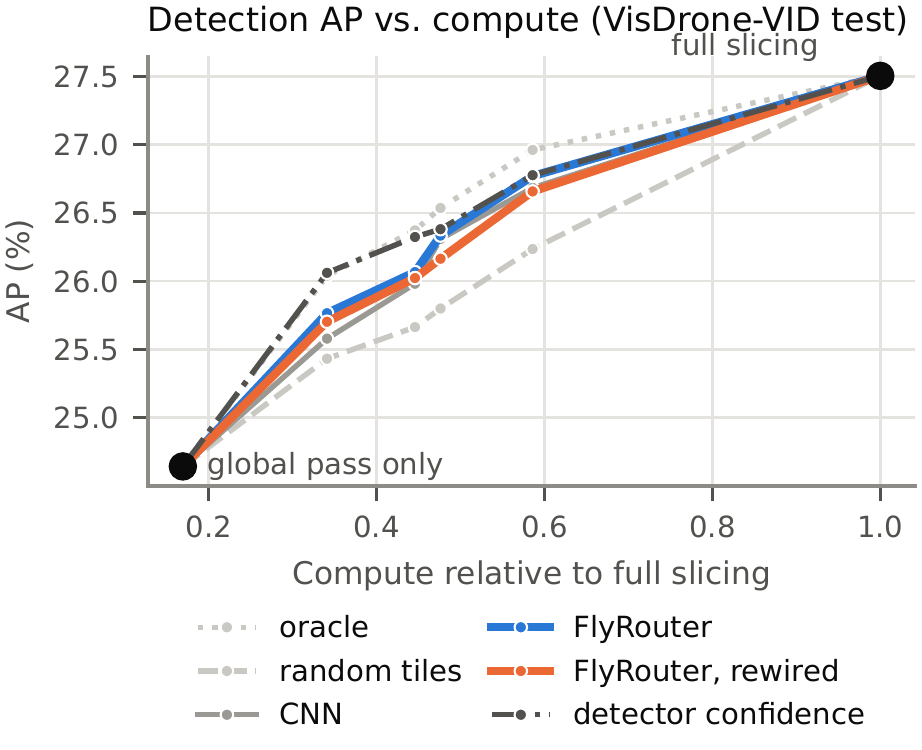}
  \caption{\textbf{Accuracy--compute trade-off} (VisDrone-VID test, YOLO11m). Routing recovers most of the gap between the global pass and full slicing at less than half the compute.}
  \label{fig:pareto}
\end{figure}

\begin{figure}[!htbp]
\centering
\includegraphics[width=\linewidth]{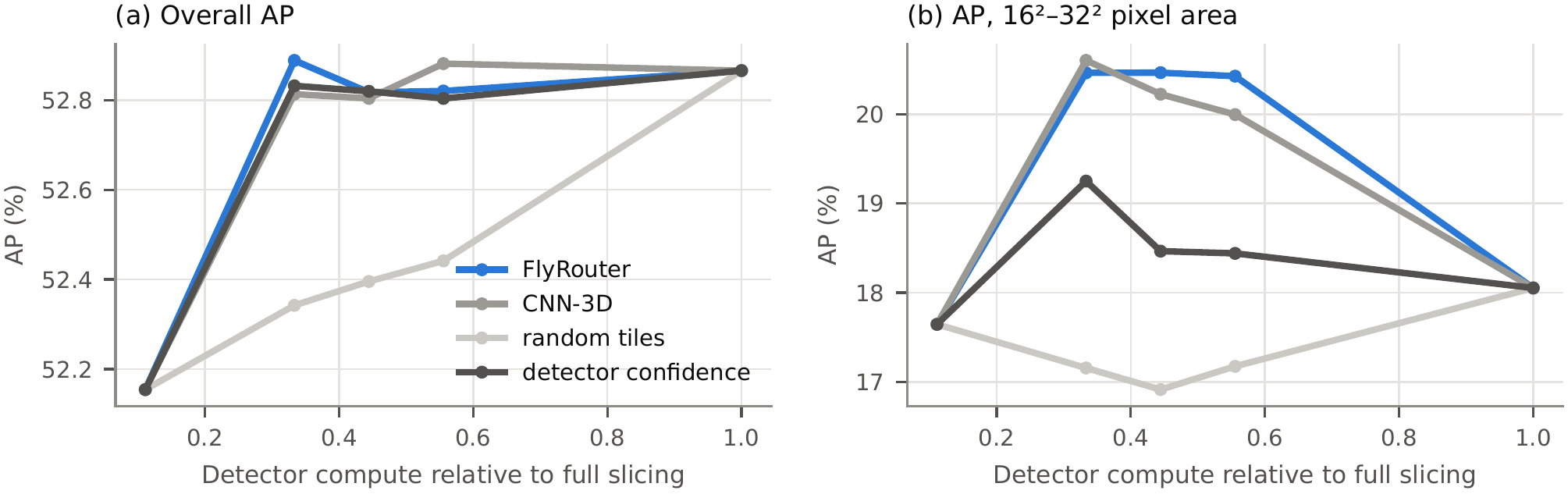}
\caption{\textbf{Anti-UAV (visible) accuracy versus relative detector-pass cost.} All curves include the global pass; the one-third point selects two of eight tiles. The AP$_S$ bin is native area $16^2$--$32^2$ and excludes tiny objects. Detection rows are single evaluations.}
\label{fig:antiuav_pareto}
\end{figure}

\Cref{fig:pareto,fig:antiuav_pareto} give the full accuracy--compute curves behind \cref{tab:detection,tab:antiuav}.

\subsection{Where routing loses detection accuracy}
\label{sec:supp_headroom}
\Cref{tab:supp_reference} compares learned routers with two references computed from the same cached global and per-tile detections (VisDrone-VID test, YOLO11m, 640-px tiles, single router seed).
The \emph{occupancy oracle} selects the tiles that contain ground-truth objects, the target every router is trained on.
The \emph{detection-aware reference} (the ``detection-aware oracle'' of \cref{sec:detection}) selects, per frame, the $k$ tiles that maximise matched true positives of the detector (IoU${\ge}0.5$, score${\ge}0.3$; exhaustive search when ${\le}300$ subsets, otherwise greedy). It uses ground truth and is a per-frame surrogate, not a proven upper bound, because dataset AP is not additive over frames.

\begin{table}[!htbp]
\centering
\caption{\textbf{Detection-aware selection} (VisDrone-VID test AP, YOLO11m). Global pass only: 24.64; full slicing: 27.50. Random tiles are redrawn in every evaluation, so their AP differs from \cref{tab:detection} (25.66) by a few hundredths.}
\label{tab:supp_reference}
\setlength{\tabcolsep}{5pt}
\begin{tabular}{@{}lcc@{}}
\toprule
Tile selection & $\rho{=}0.2$ & $\rho{=}0.5$ \\
\midrule
Random & 25.70 & 26.22 \\
CNN-3D & 26.04 & 26.68 \\
\method & 26.13 & 26.77 \\
CEASC-style & 26.15 & 26.66 \\
Occupancy oracle (GT objects) & 26.37 & 26.96 \\
Detection-aware ref. (GT + dets.) & \textbf{27.10} & \textbf{27.43} \\
\bottomrule
\end{tabular}
\end{table}

\paragraph{The routing target is the bottleneck.}
At $\rho{=}0.2$ the detection-aware reference reaches 27.10 AP, 0.95 above the best learned router and 0.73 above the occupancy oracle; at $\rho{=}0.5$ it is within 0.07 AP of full slicing.
Learned routers are already within 0.2--0.35 AP of their own target, so better occupancy prediction cannot close the gap; a different target is needed. Penalising false positives in the reference ($\mathrm{TP}-0.5\,\mathrm{FP}$) lowers it to 26.58 / 26.81 AP.

\paragraph{Training on detection gain does not recover it.}
Routers retrained on a per-tile incremental-benefit target (matched detections that only the full-resolution tile provides), three seeds each, reach at $\rho{=}0.2$ / $0.5$: CEASC-style 26.23 / 26.86, \method{} 25.77 / 26.49, CNN-3D 25.77 / 26.40 and rewired teacher 25.87 / 26.57, against 26.16 / 26.66 (CEASC-style) and 26.07 / 26.70 (\method) when trained on occupancy (three-seed means of \cref{tab:detection}; \cref{tab:supp_reference} lists single seeds). The detector-feature router gains 0.1--0.2 AP and the motion routers lose slightly; a soft IoU-gain variant was likewise not better. Predicting \emph{which} tile changes the detector output appears to require the detector's own features.

\paragraph{Boundary handling.}
Our pipeline drops tile detections that touch an interior tile edge. Keeping them only when no other selected tile contains the whole box costs 0.4--0.5 AP, and never dropping them costs 0.9--1.4 AP, for every selection policy.

\subsection{Routing without the global pass}
Here the detector sees only the routed tiles, so no detector feedback is available. The wiring then does not change routed AP at any budget ($\rho{=}0.1$--$0.5$): at $\rho{=}0.2$, measured networks reach 18.2 AP, degree-preserving rewirings 18.3 and sign-respecting random graphs 19.2; the CNN router reaches 17.9, and the CEASC-style router, which needs global-pass features, 19.5 as a reference. A Jonckheere--Terpstra test for a monotone trend across controls ordered by how much measured structure they keep finds none ($p{\ge}0.96$ at every budget). The prior does not replace detector feedback.

\subsection{Measured latency}
\label{sec:supp_latency}
\Cref{tab:supp_latency} gives the A100 timings behind \cref{sec:detection}, and \cref{tab:supp_latency_gpus} repeats the measurement on older GPUs. There the routed system runs at 61\,fps (RTX 2080 Ti, TensorRT) and 17\,fps (GTX 1080 Ti, PyTorch) at native resolution, with speed-ups over full slicing of 1.6--2.6$\times$ at native and 1080p resolution and 3.3--3.8$\times$ at 4K. These ratios exceed the A100 TensorRT ones quoted in the main text (up to 2.8$\times$) because full slicing is slower in PyTorch and on older GPUs, not because the router is faster. Router and detector are timed separately, not as one jointly profiled pipeline, and edge-device latency is not measured.

\begin{table}[!htbp]
\centering
\caption{\textbf{Measured latency per frame} (ms; YOLO11m VID+DET, NVIDIA A100-80GB, FP16, selected tiles batched into one detector call; mean over 300 frames, 150 at 4K, and 3 repeats, std across repeats ${\le}0.5$\,ms; data loading excluded, idle GPU).
``4K'': VisDrone-VID test frames up-scaled $2.82{\times}$ to $3840{\times}2160$ (latency only; AP is not evaluated at 4K).
Routers are timed separately at native resolution and added to the routed rows in \cref{sec:detection} (router latency: \method student 1.9, CNN-ConvGRU 2.6, QueryDet-style 1.6, CEASC-style 1.4\,ms); the connectome teacher is used only for the scientific comparison and is not part of the deployed pipeline.}
\label{tab:supp_latency}
\setlength{\tabcolsep}{3.5pt}
\begin{tabular}{@{}lccccc@{}}
\toprule
& & \multicolumn{2}{c}{Native $1360{\times}765$} & \multicolumn{2}{c}{4K} \\
\cmidrule(lr){3-4}\cmidrule(l){5-6}
Configuration & Tiles & PyTorch & TensorRT & PyTorch & TensorRT \\
\midrule
Global pass only & 0 / 0 & 12.5 & 6.1 & 13.1 & 5.9 \\
Routed, $\rho{=}0.2$ & 2 / 6 & 15.5 & 9.2 & 23.0 & 17.0 \\
Routed, $\rho{=}0.5$ & 3 / 14 & 17.0 & 11.0 & 56.3 & 45.4 \\
Full slicing & 6 / 28 & 22.8 & 24.3 & 76.3 & 52.7 \\
\bottomrule
\end{tabular}
\end{table}

\begin{table}[!htbp]
\centering
\caption{\textbf{System speed across GPUs} (ms per frame, YOLO11m VID+DET, FP16, protocol of \cref{tab:supp_latency}; median of 3 repeats).
Each cell: routed ($\rho{=}0.2$, including the distilled student router) / full slicing, and the speed-up.
1080p: frames up-scaled to $1920{\times}1080$ (8 tiles for full slicing); 4K: 28 tiles.
Student router: 1.9 (A100), 2.8 (RTX 2080 Ti), 3.0\,ms (GTX 1080 Ti).
The GTX 1080 Ti has no TensorRT result (its driver does not support current TensorRT) and runs FP16 slowly; 1080p was not measured on the A100.}
\label{tab:supp_latency_gpus}
\setlength{\tabcolsep}{2.5pt}
\begin{tabular}{@{}llccc@{}}
\toprule
GPU & Backend & Native $1360{\times}765$ & 1080p & 4K \\
\midrule
A100-80GB & TensorRT & 11.1 / 24.3 \,(2.2$\times$) & -- & 18.9 / 52.7 \,(2.8$\times$) \\
          & PyTorch  & 17.4 / 22.8 \,(1.3$\times$) & -- & 24.9 / 76.3 \,(3.1$\times$) \\
RTX 2080 Ti & TensorRT & 16.5 / 30.5 \,(1.9$\times$) & 16.7 / 39.0 \,(2.3$\times$) & 29.8 / \phantom{0}97.3 \,(3.3$\times$) \\
            & PyTorch  & 24.8 / 40.9 \,(1.6$\times$) & 25.1 / 58.5 \,(2.3$\times$) & 45.0 / 171.8 \,(3.8$\times$) \\
GTX 1080 Ti & PyTorch  & 58.1 / 117.7 \,(2.0$\times$) & 58.3 / 153.1 \,(2.6$\times$) & 123.9 / 470.5 \,(3.8$\times$) \\
\bottomrule
\end{tabular}
\end{table}

\section{Generalization}
\label{sec:supp_general}
The four checks of \cref{sec:generalization} lead to the conclusion of the main experiments.
\emph{Tile size} (\cref{tab:supp_tilesize}): 640-px tiles give the best full slicing, and at every size \method lies within 0.25 AP of the occupancy oracle and above random tiles.
\emph{Infrared Anti-UAV} (\cref{tab:supp_ir}): the CEASC-style head routes best (89.1), the measured teachers keep more drones than the rewired one (83.9--84.8 \vs 81.4), and every router except random tiles and frame difference lies within 0.4 AP of full slicing.
\emph{UAVDT} (\cref{tab:supp_uavdt}): routers trained on VisDrone-VID transfer; the retrained measured teacher matches the CNN-3D (82.9 \vs 83.0 AUC) and beats its rewiring (79.9), and the detector-feature heads again lead. Full slicing is only 0.33 AP above the global pass, so routed AP cannot separate the routers.
\emph{RT-DETR-l} (\cref{tab:supp_rtdetr}): with routers trained for YOLO11m, all routers at $\rho{=}0.2$ lie within 0.35 AP of one another, as with YOLO11m.

\begin{table}[!htbp]
\centering
\caption{\textbf{Tile size} (VisDrone-VID test, YOLO11m). Native tiles of each size are run at the detector's 640 input, so every pass costs the same and compute is counted in detector passes per frame (global + tiles). Routed rows: $\rho{=}0.2$, router seed 42; random tiles are a single draw (25.65 at 640\,px \vs 25.66 in \cref{tab:detection}).}
\label{tab:supp_tilesize}
\setlength{\tabcolsep}{3pt}
\begin{tabular}{@{}lcccc@{}}
\toprule
Tile size (px) & 320 & 480 & 640 & 960 \\
\midrule
Passes, routed / full & 4.9 / 19.3 & 3.3 / 10.8 & 2.8 / 7.0 & 2.3 / 4.0 \\
Global pass only & 24.64 & 24.64 & 24.64 & 24.64 \\
Full slicing & 26.60 & 27.15 & 27.50 & 26.38 \\
Random tiles & 24.66 & 24.97 & 25.65 & 25.73 \\
CNN-3D & 25.01 & 25.24 & 26.04 & 26.12 \\
QueryDet-style & 24.77 & 25.21 & 26.12 & 26.01 \\
\method & 24.99 & 25.34 & 26.13 & 26.16 \\
Oracle & 25.08 & 25.49 & 26.37 & 26.03 \\
\bottomrule
\end{tabular}
\end{table}

\begin{table}[!htbp]
\centering
\caption{\textbf{Anti-UAV infrared, test} ($640{\times}512$, 256-px tiles up-sampled to 640, nine tiles). Routing recall at tight budgets and detection with one routed tile plus the global pass (20\% of full-slicing compute). Mean over 3 router seeds where available.}
\label{tab:supp_ir}
\setlength{\tabcolsep}{3pt}
\begin{tabular}{@{}lcccc@{}}
\toprule
Router & RR@1\% & RR@2\% & AP & AP$_S$ \\
\midrule
Global pass only (10\% compute) & -- & -- & 45.97 & 39.25 \\
Full slicing (100\% compute) & -- & -- & 47.06 & 39.03 \\
Random tiles & 0.0 & 0.0 & 46.07 & 39.19 \\
Frame difference & 65.7 & 72.2 & 46.27 & 39.48 \\
Appearance (RGB CNN) & 77.7 & 83.8 & 47.01 & 39.89 \\
CNN-3D & 87.5\spm1.2 & 91.7 & 46.83 & 39.08 \\
QueryDet-style & 86.8\spm0.4 & 93.1 & 46.73 & 39.09 \\
CEASC-style & \textbf{89.1\spm0.6} & \textbf{93.9} & 46.75 & 39.19 \\
\midrule
\method, published teacher & 84.8\spm0.9 & 89.6 & 46.85 & 39.06 \\
\method, retrained measured & 83.9\spm0.3 & 89.1 & 46.87 & 39.10 \\
\method, rewired & 81.4\spm1.5 & 86.5 & 46.87 & 39.14 \\
\method, untrained wiring & 77.5 & 83.6 & 46.69 & 39.08 \\
\bottomrule
\end{tabular}
\end{table}

\begin{table}[!htbp]
\centering
\caption{\textbf{UAVDT test}, routers trained on VisDrone-VID (transfer) or on UAVDT train (in-domain; 5 training videos held out for selection). Detection with the VisDrone YOLO11m (car/van $\to$ car, truck, bus), 480-px tiles at 640, one routed tile of six ($\rho{=}0.17$). Global pass 20.03 AP, full slicing 20.36 AP. Mean$\pm$std over 3 router seeds (in-domain measured/rewired: one run).}
\label{tab:supp_uavdt}
\setlength{\tabcolsep}{3pt}
\begin{tabular}{@{}lccc@{}}
\toprule
Router & AUC, transfer & AUC, in-domain & AP, transfer \\
\midrule
Frame difference & 74.6 & -- & -- \\
Appearance (RGB CNN) & 78.5\spm1.4 & -- & 19.41\spm0.32 \\
CNN-3D & 83.0\spm1.5 & 79.5\spm0.6 & 19.60\spm0.28 \\
QueryDet-style & \textbf{87.2\spm1.3} & -- & 20.01\spm0.06 \\
CEASC-style & 86.4\spm0.1 & -- & 20.14\spm0.00 \\
\method, published teacher & 80.0\spm0.2 & 78.4\spm0.7 & 19.56\spm0.37 \\
\method, retrained measured & 82.9\spm0.8 & 79.9 & 19.66\spm0.41 \\
\method, rewired & 79.9\spm1.0 & 77.2 & 20.03\spm0.04 \\
Random tiles / Oracle & 27.6 / 97.2 & -- & 19.68 / 19.98 \\
\bottomrule
\end{tabular}
\end{table}

\begin{table}[!htbp]
\centering
\caption{\textbf{RT-DETR-l}~\cite{zhao2024rtdetr} (VisDrone-VID + sliced DET, FP32, learning rate $5{\cdot}10^{-5}$; validation mAP$_{50:95}$ 0.260) on VisDrone-VID test, routed with the YOLO11m-trained routers (seed 42).}
\label{tab:supp_rtdetr}
\setlength{\tabcolsep}{4pt}
\begin{tabular}{@{}lcc@{}}
\toprule
Method & Compute & AP \\
\midrule
Global pass only & 0.17 & 23.77 \\
Full slicing & 1.00 & 26.00 \\
Random / Oracle, $\rho{=}0.2$ & 0.45 & 25.00 / 25.35 \\
\method / CNN-3D, $\rho{=}0.2$ & 0.45 & 25.19 / 25.21 \\
QueryDet-style / detector confidence, $\rho{=}0.2$ & 0.45 & 25.14 / 25.23 \\
\bottomrule
\end{tabular}
\end{table}

\subsection{Routing on all datasets}
\label{sec:supp_alldata}
\begin{figure}[!htbp]
  \centering
  \includegraphics[width=\linewidth]{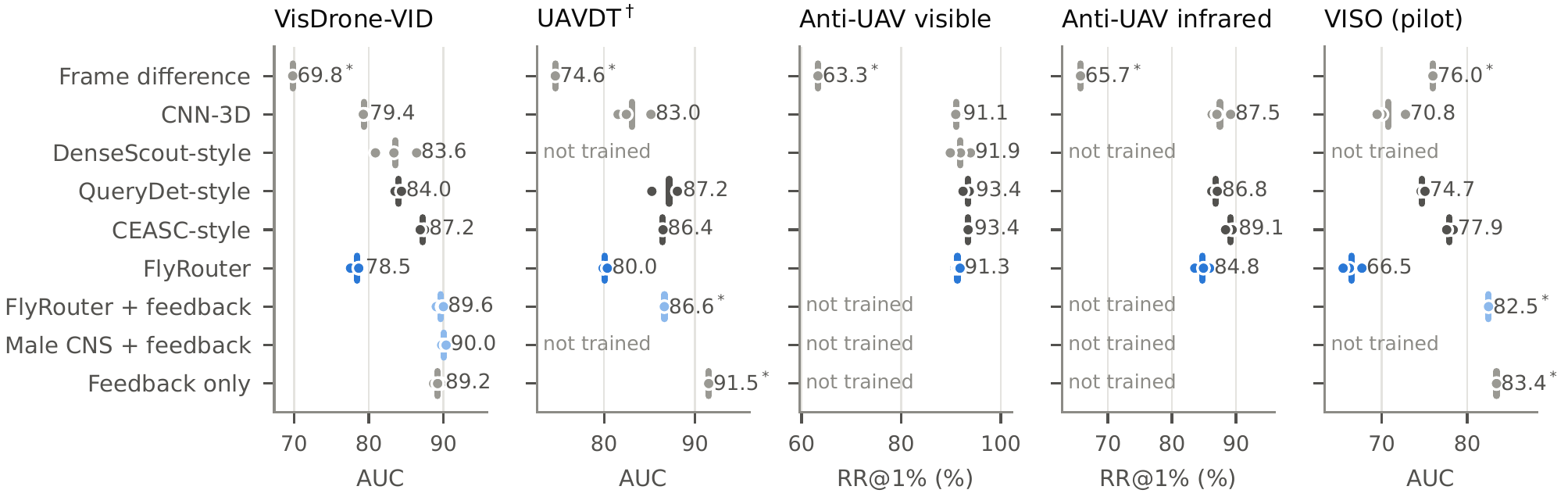}
  \caption{\textbf{Routing quality on every routing test set.} \method (published FlyVis teacher) next to frame difference, a parameter-matched CNN-3D, a DenseScout-style image selector, our QueryDet- and CEASC-style re-implementations on the detector's global-pass features, and the closed-loop routers (v2, and the male-CNS pathway on VisDrone-VID). Dots: seeds; bar: mean; $^*$single run. VisDrone-VID, UAVDT, VISO: routing-recall AUC (budgets 10--50\%); Anti-UAV: \% of drones kept with 1\% of grid cells. $^\dagger$UAVDT routers are trained on VisDrone-VID (transfer); the closed-loop and feedback-only rows are trained on UAVDT. VISO is a pilot (labels cover moving cars only) and is not in the main tables. Detector-feature routers beat \method on every dataset, and detector feedback gives the best router wherever it was trained; \method matches the CNN on VisDrone-VID and Anti-UAV (visible) and trails it on UAVDT, infrared and VISO.}
  \label{fig:routing_all}
\end{figure}

\begin{figure}[!htbp]
  \centering
  \includegraphics[width=0.85\linewidth]{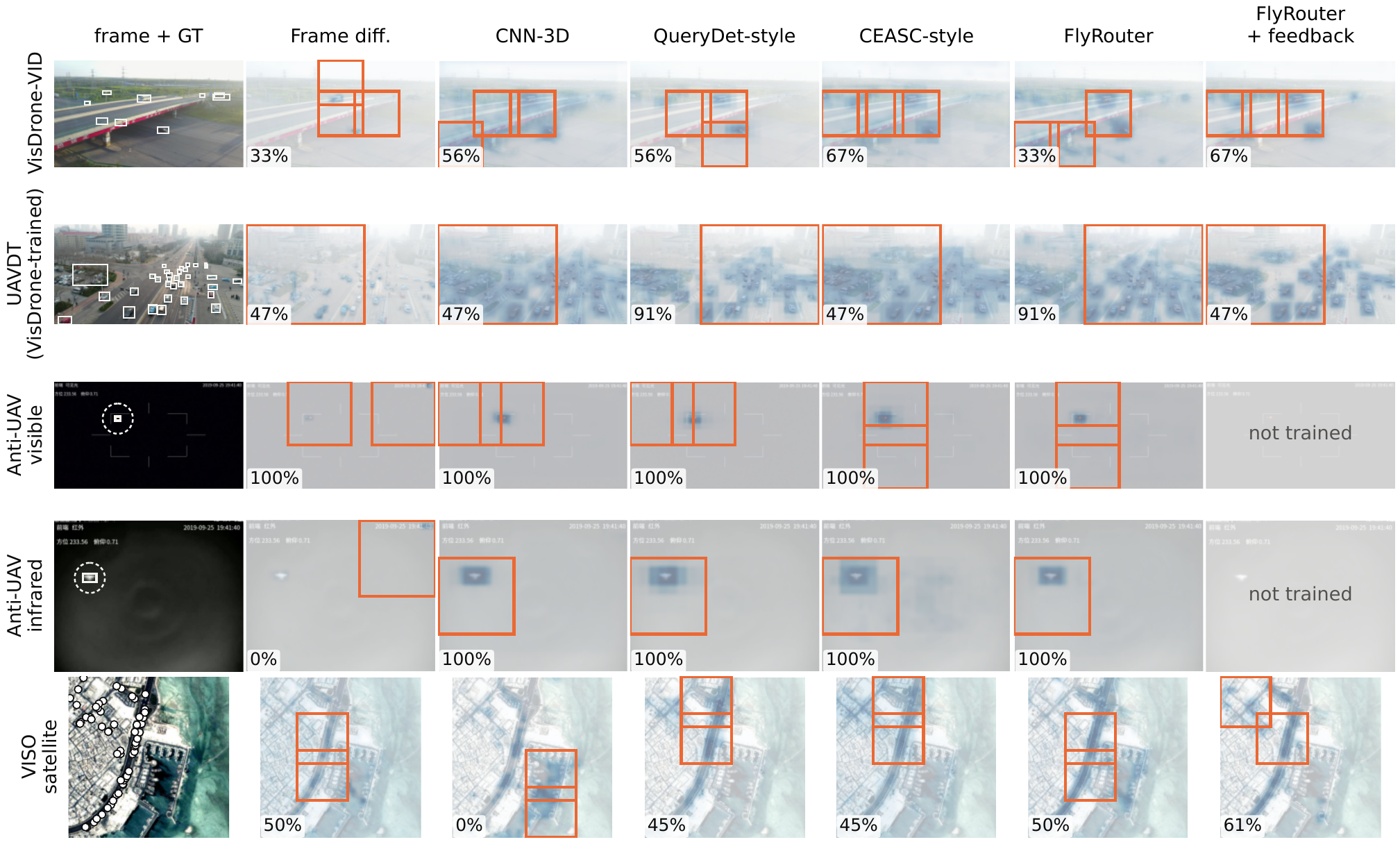}
  \caption{\textbf{Qualitative routing on one frame per test set.} The frame is chosen by a fixed rule that does not look at any router: the middle test video among those at the highest resolution, and its middle frame. Blue: router map (min--max normalised per panel); orange: tiles selected at the budgets of the detection experiments ($\rho{=}0.2$ VisDrone-VID, 0.17 UAVDT, 0.16 Anti-UAV visible, 0.11 infrared, 0.125 VISO); number: share of GT objects whose centre lies in a selected tile. White: GT boxes (VISO: object centres; Anti-UAV: dashed ring around the drone). Single frames are illustrative only; aggregate results are in \cref{fig:routing_all}.}
  \label{fig:qualitative_all}
\end{figure}

\Cref{fig:routing_all} summarises routing quality on all five routing test sets, and \cref{fig:qualitative_all} shows one frame per set chosen by a router-independent rule.
In the dense aerial scenes (VisDrone-VID, UAVDT) all learned routers concentrate on the roads but rank the tiles differently: on the VisDrone-VID frame the CEASC-style router and the closed loop cover 67\% of the objects, \method and frame difference 33\%; on the UAVDT frame \method and the QueryDet-style router cover 91\%, the others 47\%.
For the single drone of Anti-UAV, every learned router places its peak on the target; frame difference misses it in the infrared frame.
On VISO (cars of about 6\,px), \method is the weakest learned router (66.5 AUC), and detector feedback helps most (83.4).

\FloatBarrier
\section{Beyond the motion pathway}
\label{sec:supp_v2v3}
\begin{table}[!htbp]
\centering
\caption{\textbf{v2/v3/V3M routers, VisDrone-VID test}: routing-recall AUC, RR@30, and RR@30 by size and speed, as in \cref{tab:routing}; right: routed-detection AP (YOLO11m, as in \cref{tab:detection}) at $\rho{=}0.2$ / $0.5$, mean over the same seeds (std ${\le}0.15$). Mean$\pm$std over seeds ($n$); rewired rows pool one router per rewired specification. $p$: two-sided $t$-test of AUC against the parent row for rewired/ablated rows, else $^a$v3 \vs v2 open loop, $^b$\vs feedback only, $^c$V3M \vs v3. Detection references at $\rho{=}0.2$ / $0.5$: random 25.66 / 26.20, detector confidence 26.32 / 26.78; global pass 24.64, full slicing 27.50. $^\ast$Single seed. --: not evaluated.}
\label{tab:v2v3}
\small\setlength{\tabcolsep}{3pt}
\begin{tabular}{@{}lcccccccccc@{}}
\toprule
& & \multicolumn{7}{c}{Routing} & \multicolumn{2}{c}{Detection AP} \\
\cmidrule(lr){3-9}\cmidrule(l){10-11}
Router & $n$ & AUC & RR@30 & tiny & small & static & fast & $p$ & $\rho{=}0.2$ & $0.5$ \\
\midrule
\multicolumn{11}{@{}l}{\emph{Open loop}}\\
Motion pathway only (\cref{tab:routing} teacher) & 4 & 78.5\spm0.5 & 83.7 & 84.2 & 85.3 & 78.6 & 83.7 & & 26.07 & 26.70 \\
+ lobula (v2) & 3 & 79.7\spm0.8 & 85.2 & 83.9 & 86.9 & 81.4 & 84.2 & & 26.04 & 26.70 \\
\quad lobula rewired & 3 & 79.8\spm1.3 & 85.4 & 84.3 & 88.0 & 80.8 & 84.8 & 0.95 & -- & -- \\
+ lobula + central + MB (v3) & 3 & 78.1\spm0.6 & 83.5 & 81.1 & 84.7 & 77.1 & 84.5 & 0.06$^a$ & 26.05 & 26.71 \\
\quad central wiring rewired & 3 & 78.9\spm0.9 & 84.6 & 83.6 & 86.3 & 80.1 & 84.1 & 0.28 & -- & -- \\
\quad no central brain & 3 & 77.9\spm0.3 & 83.3 & 81.6 & 84.6 & 76.0 & 83.9 & 0.59 & -- & -- \\
Male CNS throughout (V3M) & 3 & 77.3\spm0.8 & 82.2 & 78.2 & 83.1 & 74.7 & 82.8 & 0.26$^c$ & 25.98 & 26.50 \\
\quad no central brain & 3 & 77.6\spm0.3 & 82.8 & 82.2 & 83.9 & 76.4 & 83.0 & 0.63 & 26.05 & 26.63 \\
\quad male central wiring rewired & 3 & 77.4\spm1.2 & 82.6 & 82.3 & 83.9 & 75.8 & 81.9 & 0.94 & -- & -- \\
\quad optic lobe rewired (FlyVis retrained) & 3 & 75.7\spm0.3 & 80.5 & 80.3 & 78.9 & 79.3 & 76.8 & 0.03 & -- & -- \\
8 extra fly-eye input banks$^\ast$ & 1 & 86.3 & 92.5 & 94.6 & 92.8 & 91.9 & 89.4 & & -- & -- \\
\midrule
\multicolumn{11}{@{}l}{\emph{Closed loop (detector feedback at $t{-}1$)}}\\
Feedback only, no fly features & 3 & 89.2\spm0.5 & 96.7 & 97.3 & 97.7 & 97.8 & 93.2 & & 26.22 & 26.68 \\
+ motion + lobula (v2) & 3 & 89.6\spm0.5 & 96.9 & 97.1 & 97.7 & 97.8 & 93.4 & 0.34$^b$ & 26.25 & 26.74 \\
\quad no lobula & 3 & 89.3\spm0.5 & 97.0 & 96.9 & 97.7 & 97.7 & 94.2 & 0.50 & -- & -- \\
\quad + spatial working memory & 3 & 89.6\spm0.2 & 97.0 & 97.2 & 97.8 & 98.0 & 93.9 & 1.00 & -- & -- \\
+ central + MB (v3) & 3 & 89.4\spm0.9 & 96.8 & 96.7 & 97.5 & 97.7 & 93.3 & 0.77 & 26.24 & 26.72 \\
\quad no central brain & 3 & 89.4\spm0.6 & 96.7 & 96.9 & 97.5 & 97.8 & 92.5 & 0.94 & 26.25 & 26.73 \\
\quad no mushroom body & 3 & 88.8\spm0.6 & 96.4 & 96.6 & 97.4 & 97.0 & 92.3 & 0.34 & 26.26 & 26.71 \\
Male CNS throughout (V3M) & 3 & \best{90.0\spm0.3} & 97.2 & 97.2 & 97.9 & 98.1 & 94.2 & 0.06$^b$ & 26.26 & 26.74 \\
\midrule
\textcolor{inkgrey}{CEASC-style, single frame (\cref{tab:routing})} & 3 & \textcolor{inkgrey}{87.2\spm0.2} & \textcolor{inkgrey}{93.4} & \textcolor{inkgrey}{91.0} & \textcolor{inkgrey}{92.6} & \textcolor{inkgrey}{90.7} & \textcolor{inkgrey}{91.7} & & \textcolor{inkgrey}{26.16} & \textcolor{inkgrey}{26.66} \\
\textcolor{inkgrey}{Oracle (GT occupancy)} & -- & \textcolor{inkgrey}{90.4} & \textcolor{inkgrey}{99.0} & \textcolor{inkgrey}{99.8} & \textcolor{inkgrey}{99.6} & \textcolor{inkgrey}{99.0} & \textcolor{inkgrey}{98.8} & & \textcolor{inkgrey}{26.37} & \textcolor{inkgrey}{26.96} \\
\bottomrule
\end{tabular}
\end{table}

This section details the lobula, central-brain and detector-feedback routers of \cref{sec:generalization}, the second-connectome case study of \cref{sec:topology}, and the lesion map of \cref{sec:lesions} (\cref{fig:brain_map}). We test three nested extensions of the motion-pathway router, v2, v3 and V3M; the optic lobe of V3M is the male-CNS network of the case study.

\subsection{Models}
\emph{Lobula (v2).} A type-level rate model on the $72{\times}128$ teacher maps, wired from FlyWire v783~\cite{dorkenwald2024flywire}. For each target type (lobula columnar LC11, LC18, LC21, LC4; lobula plate--lobula columnar LPLC1/2; horizontal and vertical system tangential cells HS$\times$3 and VS1--6) we keep the measured input shares and signs (acetylcholine $+$, GABA/glutamate $-$) from FlyVis, lobula-plate intrinsic (LPi) and lobula intrinsic (Li) types, disk receptive fields from column counts, and LC$\to$LC lateral input; scale, time constant and bias are learned. An object-motion channel subtracts the HS/VS wide-field average from local T4/T5. Time constants use the exact update $1-e^{-\Delta t/\tau}$; a clamped approximation tried first kept $\tau$ from learning, and replacing it changed AUC by at most 0.5 (closed loop 89.57 $\to$ 89.61, open loop 79.17 $\to$ 79.69).

\emph{Central brain and mushroom body (v3).} From the male central nervous system (CNS) v1.0 connectome~\cite{malecns2026}: 120 visual projection neuron (VPN) types, 44 intermediates and 49 central types in the posterior ventrolateral and posterior lateral protocerebrum and the anterior optic tubercle (PVLP, PLP, AOTU), 12 descending neurons (DNs) and 12 centrifugal types with top-down gain on the visual maps; a mushroom body (MB) of 206 Kenyon cells with measured claw statistics, $k$-winner-take-all inhibition by the anterior paired lateral (APL) neuron (10\%) and a per-location familiarity trace warped with the camera; an efference copy of camera motion suppresses wide-field cells.

\emph{Male CNS throughout (V3M).} The optic lobe is rebuilt from the male CNS as well. Every male optic-lobe neuron is mapped to a hexagonal column (lattice axes $u{=}\text{hex1}$, $v{=}{-}\text{hex2}$, which maximises synapse counts between nearest neighbours; FlyVis uses the opposite handedness); we keep the 52 FlyVis types present in the male data and add the 78 medulla and lobula types that feed the modelled projection neurons, LC10 and the mushroom-body input neurons (aMe12, MeVP41, LoVP42). Each connection's spatial kernel is the column-offset distribution of its synapses, truncated at 90\% of the mass; retina and CT1 (a single non-columnar cell in the male data) come from FlyVis. The result has 139 types, 49.7k neurons and 4.4M connections (FlyVis: 45.7k / 1.5M) and is trained on Sintel optic flow with the recipe of \cref{sec:topology}; a degree-preserving rewiring of the male optic lobe is trained identically as a control. Downstream, the male specification has 234 projection types with 4{,}270 receptive-field kernels measured from synapse positions (instead of disks), LC10a coverage 0.29$\to$0.44 and LC11 0.61$\to$0.86, and the router reads 125 cell types. The male-specific P1 neurons, which gate LC10 input to the AOTU, are driven by the detector's confidence at $t{-}1$ as a stand-in for courtship cues (closed loop only).

\emph{Closed loop.} The router additionally receives its own map and the detector's output at $t{-}1$ (global pass plus the tiles selected at $t{-}1$), warped by the frame-to-frame homography, through a zero-initialised branch. Feedback detections come from a detector trained on the training split only.

\emph{Rewired controls.} Degree-preserving rewirings of the lobula (three specifications, 27--36\% of edges kept), of the central wiring (three specifications each for v3 and V3M; for V3M about 577 edges swapped, OA-AL2i1 kept), and of the male optic lobe (one FlyVis network retrained on the rewired wiring, three router seeds), with identical training.

\emph{Implementation notes.} (i) The male data contain only four Kenyon-cell input types, fewer than the five claws per cell; drawing claws without replacement would make all 206 Kenyon cells identical (constant output, zero gradient), so V3M draws claws with replacement and random strength, while v3 follows the measured statistics. (ii) The octopaminergic OA-AL2i1 flight-state input is always included. (iii) Central units start with bias 0.1, since types with weak modelled input (P1) would otherwise be silent at ReLU(0). (iv) Before training we audit every router: each parameter receives a gradient, features and losses are finite, outputs are causal, and clip and streaming evaluation agree.

\subsection{Results}
\begin{figure}[!htbp]
  \centering
  \includegraphics[width=0.42\linewidth]{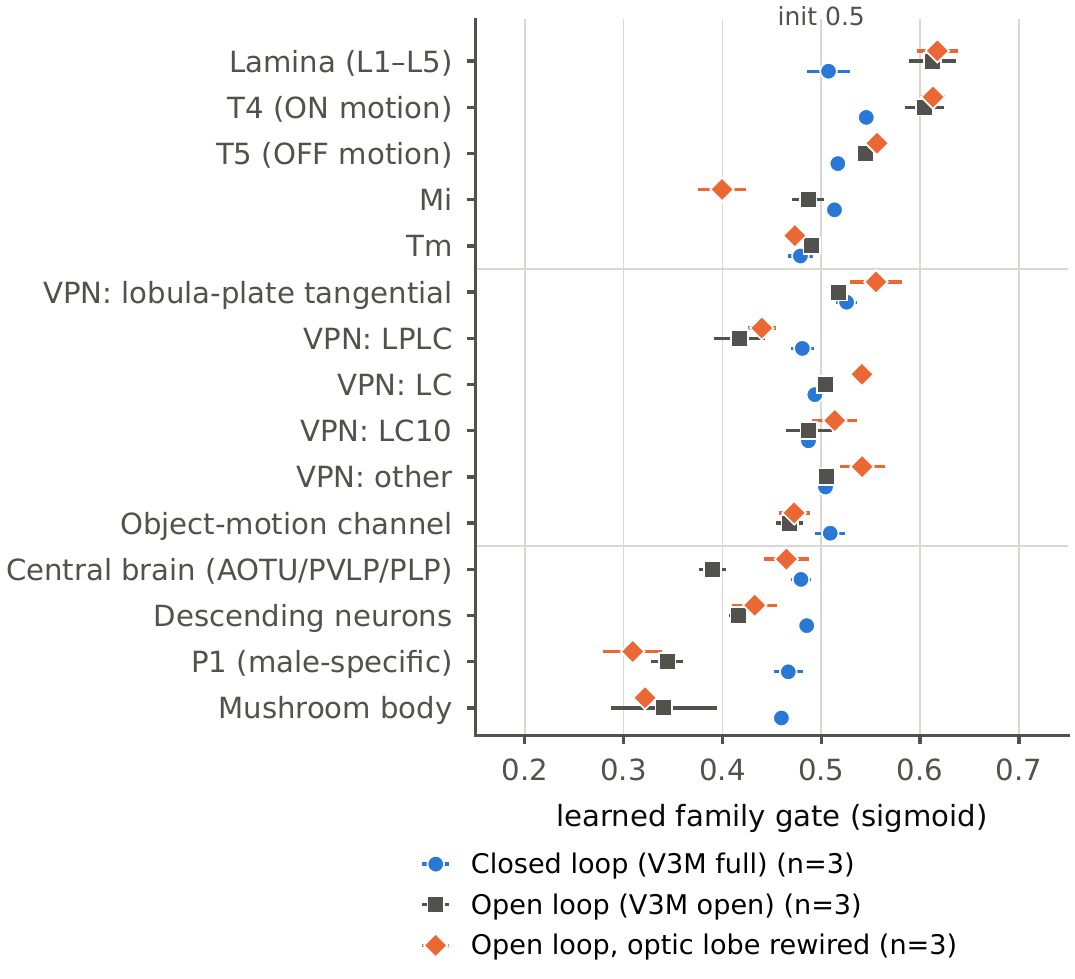}
  \caption{\textbf{Learned family gates of the V3M routers} (VisDrone-VID; mean$\pm$std over 3 seeds). Each circuit family enters the router through a sigmoid gate initialised at 0.5. Orange: the same open-loop router on a FlyVis network retrained on a rewired male optic lobe. Gates are descriptive, not lesion effects.}
  \label{fig:gates_v3}
\end{figure}

\begin{figure}[!htbp]
  \centering
  \includegraphics[width=\linewidth]{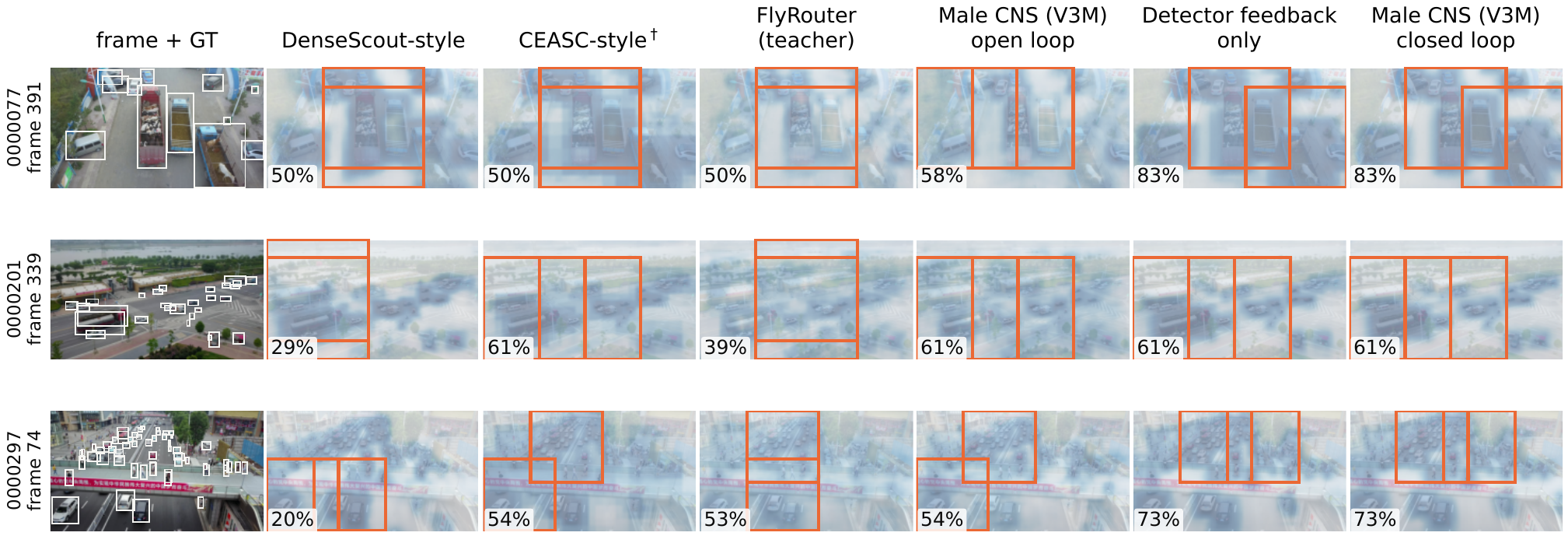}
  \caption{\textbf{Qualitative routing with the extended routers} (VisDrone-VID test). Frames chosen by a fixed rule that does not look at any router: among the test videos at least 1300\,px wide (${\ge}6$ tiles), sorted by id, the videos at the 1/4, 1/2 and 3/4 positions, and their middle frames; \cref{fig:example} uses the first. Panels as in \cref{fig:qualitative_all}: router map (blue, min--max per panel), the two tiles selected at $\rho{=}0.2$ (orange), share of GT object centres inside them. All routers seed 42. Detector feedback (two right columns) moves the tiles onto the dense traffic in the first and third frames (83\% and 73\% \vs 50--58\% and 20--54\%); the fly features change little on top of it. Single frames are illustrative only.}
  \label{fig:qualitative_v3}
\end{figure}

\begin{figure}[!htbp]
  \centering
  \includegraphics[width=0.78\linewidth]{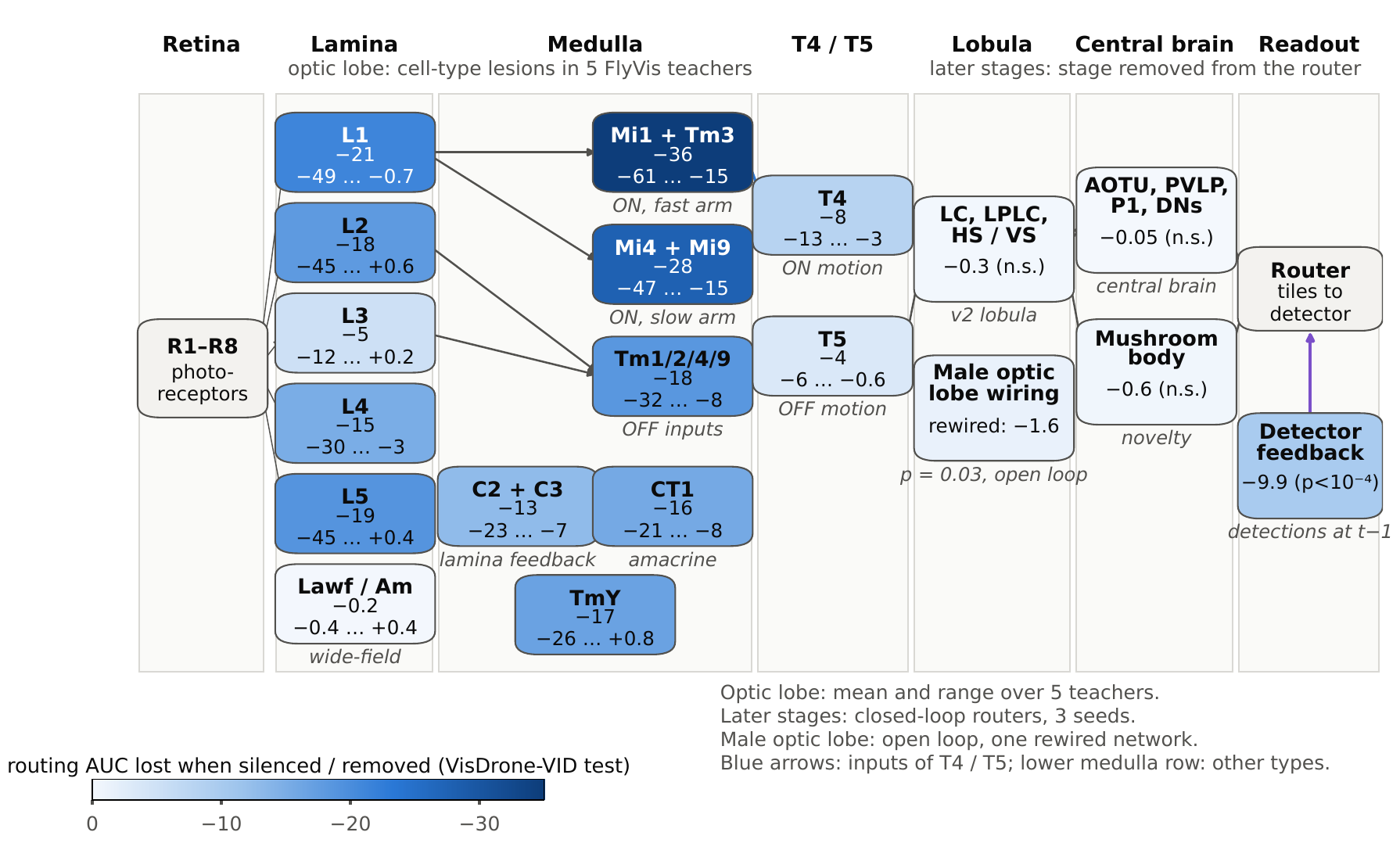}
  \caption{\textbf{Which parts of the fly visual pathway the router depends on.} Each box is a cell type or stage, coloured by the routing AUC lost when it is silenced (optic lobe; mean and range over five measured-wiring teachers, VisDrone-VID test) or removed from the router (later stages; closed-loop routers, three seeds). The inputs of the motion detectors (Mi1+Tm3, Mi4+Mi9, Tm1/2/4/9) matter far more than T4 and T5 themselves, lamina dependencies vary widely between networks, and the stages after the lobula plate cost almost nothing once detector feedback is available, which alone accounts for 9.9 AUC. The male optic-lobe box shows the cost of rewiring rather than removal.}
  \label{fig:brain_map}
\end{figure}

\Cref{tab:v2v3} lists every completed configuration.

\paragraph{Detector feedback dominates.} The detector's past output is the strongest routing signal (v2, open $\to$ closed loop: $+9.9$ AUC, $p{=}6{\cdot}10^{-5}$) and lifts recall of static objects most (RR@30 81.4 $\to$ 97.8; fast objects 84.2 $\to$ 93.4), where motion cues are weakest.

\paragraph{Fly stages add little on top.} With feedback, V3M reaches 90.0\spm0.3, the highest routing AUC we measured and 0.4 below the occupancy oracle (90.4), but only $+0.9$ over feedback alone ($p{=}0.06$) and $+0.6$ over v3 ($p{=}0.31$); none of these differences is significant with three seeds. In open loop V3M is not better than v3 (77.3 \vs 78.1, $p{=}0.26$) and is below v2 (79.7, $p{=}0.03$); removing its central brain changes nothing (77.6, $p{=}0.63$), and the v3 central stages slightly lower AUC relative to v2 ($-1.6$, $p{=}0.06$), mostly on tiny and static objects. The learned family gates agree (\cref{fig:gates_v3}): without feedback the routers turn down the central-brain, P1 and mushroom-body inputs and turn up lamina and T4; with feedback every gate stays near its initial value.

\paragraph{Wiring controls.} Neither the lobula nor the central wiring beats its degree-preserving rewirings. The measured male optic lobe routes better than its rewiring (77.3 \vs 75.7, $p{=}0.03$ over three router seeds), the same direction as the motion pathway in \cref{tab:topology}; with a single rewired network, however, this cannot yet be separated from network-to-network variation, hence ``case study'' in \cref{sec:topology}. Two runs of the same configuration and seed on different GPUs (V3M central rewiring, seed 2) gave 78.1 and 76.3 AUC, so single-network differences of 1--2 AUC are within run-to-run spread; the main comparison therefore averages three router seeds per network over 19 networks and models the seed noise (\cref{sec:supp_robust}, check (iii)).

\paragraph{Engineered inputs.} Running the teacher on eight additional input banks (colour channels, edges, monocular depth, a stabilised stream, an anomaly map and simulated events) gives the best open-loop router (86.3, one seed), but these inputs are engineered, not biological.

\paragraph{Other datasets.} On UAVDT and VISO (one seed each), feedback-only routers match or beat the full model (UAVDT 91.5 \vs 86.6; VISO 83.4 \vs 82.5), and the global pass is within 0.3 AP of full slicing, so routed detection does not separate them. On Anti-UAV (one seed each), the closed loop \emph{with} fly features keeps more drones at a 1\% budget than feedback alone, in the visible band (RR@1\% 94.0 \vs 91.2; open loop 89.2; CEASC-style 93.4) and in infrared (91.3 \vs 83.5; open loop 85.1; CEASC-style 89.1), a lead for sparse targets but not a result with single seeds; in detection all three variants lie within 0.1 AP at every budget (visible 52.82--52.89, infrared 47.04--47.06 at $\rho{=}0.2$; full slicing 52.87 / 47.06).

\paragraph{Detection.} On VisDrone-VID (\cref{tab:v2v3}, right), the closed-loop routers rank first among learned routers (26.22--26.26 AP at $\rho{=}0.2$, within 0.15 AP of the occupancy oracle) and open-loop V3M last (25.98); their spread (0.28 AP) is comparable to that of the single-frame routers in \cref{tab:detection} (0.18 AP).
\Cref{fig:qualitative_v3} shows three test frames, and \cref{fig:brain_map} places the lesion effects of \cref{sec:lesions}, together with the stage ablations above, on the anatomy of the pathway.

\FloatBarrier
\section{Negative results}
\label{sec:supp_neg}

\subsection{Temporal routing}
\label{sec:supp_temporal}
These experiments use the smaller YOLO11s detector, so all AP values are lower than in \cref{tab:detection}. \Cref{tab:supp_temporal} combines spatial routing ($\rho{=}0.3$, CNN router) with temporal policies that DETECT, PROPAGATE (constant-velocity tracker) or SKIP each frame.
Skipping frames is a worse use of the budget than skipping tiles: at nearly equal compute, full slicing on every second frame reaches 17.29 AP (compute 0.50), routed tiles on every frame 18.27 AP (0.48).
The learned temporal policy, trained on greedy oracle labels, under-detects, and retuning the oracle's compute and delay weights ($\lambda_c \in \{0.05, 0.1, 0.2\}$, $\lambda_d \in \{0.5, 1, 2\}$) does not change this: the policy selected on validation ($\lambda_c{=}0.05$, $\lambda_d{=}2$) reaches 12.04 AP at 0.16 compute on test, below fixed every-third-frame detection (14.49 AP at 0.16) and uncertainty-triggered detection (14.96 AP at 0.18). Camera-motion-compensated propagation was not evaluated.

\begin{table}[!htbp]
\centering
\caption{\textbf{Temporal policies} (VisDrone-VID test, YOLO11s). Compute is relative to full slicing on every frame.}
\label{tab:supp_temporal}
\setlength{\tabcolsep}{3pt}
\begin{tabular}{@{}llccc@{}}
\toprule
Tiles & Policy & Detect rate & Compute & AP \\
\midrule
all & every frame & 1.00 & 1.00 & 19.35 \\
all & every 2nd, propagate & 0.50 & 0.50 & 17.29 \\
all & every 2nd, skip & 0.50 & 0.50 & 17.00 \\
all & uncertainty-triggered & 0.38 & 0.38 & 15.80 \\
routed $\rho{=}0.3$ & every frame & 1.00 & 0.48 & 18.27 \\
routed $\rho{=}0.3$ & every 2nd, propagate & 0.50 & 0.24 & 16.23 \\
routed $\rho{=}0.3$ & uncertainty-triggered & 0.37 & 0.18 & 14.96 \\
routed $\rho{=}0.3$ & learned policy (default weights) & 0.27 & 0.13 & 10.92 \\
global only & every frame & 1.00 & 0.17 & 15.33 \\
\bottomrule
\end{tabular}
\end{table}

\subsection{Motion-gated detector features}
\label{sec:supp_negative}
We tested whether teacher activity can modulate the detector directly: each detection-head input is multiplied by $1 + \tanh(g(M))$, with $M$ the motion map and $g$ a small zero-initialised convolutional net, and YOLO11m is fine-tuned for 3 epochs on 30k VisDrone-VID crops.
Full-slicing test AP: no gate 26.57 / 26.61 (2 seeds), measured teacher 26.84, retrained measured 26.93, rewired 26.92, frame-difference channels 26.66; the pretrained detector without fine-tuning reaches 26.87. The gate adds at most 0.3 AP over the matched fine-tuning baseline, with no dependence on wiring.
This experiment has its own inference code (every second test frame, its own NMS), so only differences between its variants are meaningful: the same pretrained detector reaches 26.87 here and 27.50 in \cref{tab:detection}.

\subsection{Monocular depth and motion parallax}
We tested depth cues the fly is thought to use.
A parallax map (residual optical flow after homography removal, split along and across the epipolar direction) raises \method{} routing AUC from 78.5 to 81.0 (three seeds) but not detection AP (26.00 / 26.71 \vs 26.07 / 26.70 at $\rho{=}0.2$ / $0.5$), and adds nothing to the CEASC-style router (AUC 85.0 \vs 87.2). The gain is not specific to the fly prior: the parameter-matched CNN-3D router with the same parallax branch improves just as much (79.4 $\to$ 80.8\spm1.0) and matches \method{} with parallax (81.0\spm0.4, $p{=}0.64$, three seeds each).
Choosing the tile zoom level from monocular depth (Depth Anything V2-S) is also negative: depth-adaptive mixed tiling reaches 25.44 / 25.97 / 26.32 AP with 1 / 2 / 3 tiles, below the best single tile size (25.96 / 26.40 / 26.69), and even ground-truth object scale (25.87 / 26.46 / 26.74) does not beat a well-chosen uniform size.

\end{document}